\newif\ifshowedits
\showeditstrue
\documentclass[sigconf,nonacm,balance=false]{acmart}
\usepackage{booktabs}
\usepackage{graphicx}
\usepackage{algorithm}
\usepackage{algpseudocode}
\usepackage{placeins}
\usepackage{tikz}
\usetikzlibrary{arrows.meta,calc,positioning,decorations.pathreplacing}
\definecolor{geomc}{HTML}{2A78D6}
\definecolor{appc}{HTML}{EB6834}
\definecolor{opac}{HTML}{1BAF7A}
\definecolor{ink}{HTML}{2B2B2A}
\tikzset{
  dia/.style={font=\fontsize{6.8}{8}\selectfont, line cap=round, line join=round, text=ink},
  box/.style={draw=black!55, rounded corners=1.5pt, align=center, inner sep=2pt, fill=white, line width=0.45pt},
  derived/.style={box, dashed, fill=black!6},
  flow/.style={-{Stealth[length=2.8pt,width=2.6pt]}, line width=0.5pt, black!60},
  gseg/.style={-{Stealth[length=3.8pt,width=3.6pt]}, line width=1.1pt, geomc},
  aseg/.style={gseg, appc}, oseg/.style={gseg, opac},
  lab/.style={font=\fontsize{6.2}{7.3}\selectfont, text=black!75, inner sep=1pt},
  head/.style={font=\fontsize{7.4}{8.8}\selectfont\bfseries, inner sep=1pt, text=ink},
  vtx/.style={circle, fill=ink, inner sep=0pt, minimum size=2.6pt},
}

\algrenewcommand\algorithmicrequire{\textbf{Input:}}
\algrenewcommand\algorithmicensure{\textbf{Output:}}
\makeatletter\@beginparpenalty=10000\makeatother 
\begin{document}
\raggedbottom
\title{Post-Training Compression of Triangle Splatting with Geometry-Guided Appearance Coding}
\author{Rezvan Joshaghani}
\affiliation{\institution{Boise State University}\city{Boise}\state{Idaho}\country{USA}}
\author{Steven Cutchin}
\affiliation{\institution{Boise State University}\city{Boise}\state{Idaho}\country{USA}}

\begin{abstract}
Triangle Splatting represents a scene with millions of triangles, and one trained model takes hundreds of megabytes. This paper proposes a codec that compresses a trained model without training images, cameras, or retraining. The geometry is coded first. The encoder and the decoder then build the same octree from the decoded triangles, and the appearance is transformed on this octree, which is never stored. On 13 scenes with one fixed setting, the files are on average 21.2 times smaller than the trained models, at a mean PSNR drop of 0.28~dB. At matched PSNR, the interpolated file sizes are on average 47.7\% below those of our image-based JPEG~XL baseline. Compared with GoDe, which removes triangles and needs the training images, our files are smaller on 4 scenes, those of GoDe are smaller on 4, and GoDe does not reach the target PSNR on 5. On average, a simpler hierarchical transform that pairs the triangles in Morton order retains 92\% of the appearance saving of the octree, and its complete files are only 2.1\% larger.
\end{abstract}

\maketitle

\section{Introduction}
\label{sec:introduction}

Radiance field methods reconstruct a scene from photographs and render new views of it in real time. 3D Gaussian Splatting (3DGS) represents the scene with Gaussian primitives \cite{kerbl20233dgs}, and Triangle Splatting replaces them with triangles, which graphics hardware and game engines already use \cite{held2026trianglesplatting}. However, the trained models are large. The 13 models in this paper contain 2.78--3.91 million triangles each and take 625--881~MiB, and a model has to be stored and transferred before its scene can be rendered.

Compression of trained models is well studied for 3DGS \cite{xie2024mesongs,xie2026mesongspp,chen2025fcgs,tian2025flexgaussian,ramlot2026potr,martin2026gsico}. A Gaussian stores its center separately from its scale and rotation, so a codec can send the centers as geometry and code the remaining parameters as attributes on the decoded centers \cite{xie2024mesongs,yang2024ggsc}. A triangle is stored as three vertices, and its nine coordinates hold the position, the orientation, and the shape together. The methods for Gaussians therefore do not apply directly to a trained triangle model.

For triangles, GoDe \cite{disario2026gode} compresses models of Triangle Splatting into progressive files. It removes triangles and fine-tunes the remaining ones, for which it needs the training images. Its file format stores the triangles in Morton order and compresses the quantized values with a general-purpose compressor, without a transform on the decoded geometry. If only the trained model is available, e.g., in an archive, its triangles cannot be fine-tuned. For this case, it is open how much the decoded triangles help to code the appearance, which takes 83\% of the bytes in a trained model.

This paper proposes a post-training codec for Triangle Splatting that reads only the saved model. The geometry is coded first. The encoder and the decoder then build the same octree from the decoded triangles, and the appearance is coded on this octree with the region-adaptive hierarchical transform (RAHT) \cite{dequeiroz2016raht}. The octree defines which triangles are transformed together. Since the decoder rebuilds it, the octree adds decoding time but no bytes. The decoded model is drawn by the original renderer. Figure~\ref{fig:pipeline} depicts both sides of the codec.

Transforms on decoded positions are established for point clouds \cite{dequeiroz2016raht,zhang2014pointcloudgraph} and for Gaussians \cite{xie2024mesongs,yang2024ggsc}. In order to measure what such a transform gains on trained triangles, we permute the attributes between the triangles and keep the transform, the quantizer, and the entropy coder. Two simpler trees then show how much of the gain requires the octree.

The contributions of this paper are as follows:
\begin{enumerate}
  \item A post-training codec for Triangle Splatting that needs no images. Its geometry coder needs 34--47\% fewer bytes than static entropy coding in checkpoint order, on par with Draco \cite{galligan2018google} and an estimated G-PCC file \cite{li2024mpeg}. Its appearance coder uses an octree that the decoder rebuilds.
  \item A controlled study of this octree on rendered images. Permuting the attributes removes at least 71\% of the appearance saving on 12 of 13 scenes. A tree that only pairs the triangles in Morton order keeps 92\% of the saving on average, and its complete files are 2.1\% larger.
  \item An evaluation of complete files on 13 scenes. With one fixed setting, the files are on average 21.2 times smaller than the trained models at a mean PSNR drop of 0.28~dB. At matched PSNR, they are on average 47.7\% smaller than those of a JPEG~XL baseline that is inspired by GSICO \cite{martin2026gsico}.
  \item A comparison with GoDe on the same 13 trained models. At the target PSNR, our files are smaller on 4 scenes, those of GoDe are smaller on 4, and GoDe does not reach the target on 5.
\end{enumerate}

\section{Related Work}
\label{sec:related-work}

\subsection{Splat Compression}
\label{sec:rw-splats}
Compression of splat representations is mostly studied for 3DGS, and a survey is given by Bagdasarian et al. \cite{bagdasarian2025survey}. One line of work reduces the model during training. Papantonakis et al. \cite{papantonakis2024reduced3dgs} prune Gaussians, lower the degree of the spherical harmonics (SH), and quantize the attributes with codebooks. Morgenstern et al. \cite{morgenstern2024gaussiangrids} arrange the Gaussian parameters in two-dimensional grids, so that conventional image codecs can compress them. ContextGS \cite{wang2024contextgs} and CAT-3DGS \cite{zhan2025cat3dgs} learn context models for the entropy coding of anchor primitives. These methods require the training images.

A second line of work, to which the proposed codec belongs, starts from a trained model. MesonGS \cite{xie2024mesongs} prunes the Gaussians, codes their positions with an octree, and applies RAHT to a part of the attributes, while MesonGS++ \cite{xie2026mesongspp} adds a hyperparameter search that meets a target file size. FCGS \cite{chen2025fcgs} compresses a model with a feed-forward network, and FlexGaussian \cite{tian2025flexgaussian} combines pruning with quantization at mixed precision. POTR \cite{ramlot2026potr} removes primitives and recomputes their SH coefficients in closed form, for which it needs the training cameras. GSICO \cite{martin2026gsico} clusters the Gaussians, arranges their parameters in images with high spatial coherence, and codes them with a conventional image codec. These codecs are designed for Gaussians. Our main baseline applies the image-based strategy of GSICO to triangles (Section~\ref{sec:external}).

GoDe \cite{disario2026gode} is the closest work to this paper, since the original Triangle Splatting is one of the five types of splats on which it is evaluated. It builds nested levels of detail from a trained model and fine-tunes them with the training images. The geometry is stored in 16-bit floats and the appearance in 8-bit integers, and both are compressed with Zstandard and shared dictionaries (version~5, Section~S4). The released code also sorts the triangles by the Morton code of their centroids,\footnote{\url{https://github.com/gaussians-on-demand/GoDe}, commit \texttt{c83695c}, read in December 2026.} so the order of its appearance already comes from the geometry. The proposed codec instead transforms the appearance on a tree that is rebuilt from the decoded geometry, codes the geometry with a context model, and keeps every trained triangle without pruning or fine-tuning. The triangle models that GoDe reports (Table~S5) are trained separately and have different numbers of triangles than ours. For that reason, we run its released code on our trained models (Section~\ref{sec:gode}).

\subsection{Geometry Coding}
\label{sec:rw-geometry}
Geometry compression was first developed for polygonal models. Deering \cite{deering1995geometry} proposed a compact format for triangle geometry, and Touma and Gotsman \cite{touma1998triangle} predict each quantized vertex from vertices that are already decoded. Snoeyink and van Kreveld \cite{snoeyink1997delaunay} showed that the points of a Delaunay triangulation can be sent in an order from which the decoder rebuilds the triangulation. The proposed codec follows the same rule, i.e., data that the decoder can rebuild is not sent. For point clouds, the MPEG standard G-PCC \cite{li2024mpeg} codes the positions with an octree or a predictive tree, and Draco \cite{galligan2018google} is an open-source library for meshes and point clouds. We use both as external geometry coders.

Codecs for Gaussians use these tools for the centers and treat scale and rotation as attributes \cite{xie2024mesongs}. Since a triangle has no separate scale and rotation, the proposed codec sends one vertex of each triangle in Morton order and codes the other two as offsets from it.

\subsection{Transforms Built from Decoded Data}
\label{sec:rw-transforms}
Several transforms use decoded positions to code the attributes of a point cloud. Zhang et al. \cite{zhang2014pointcloudgraph} apply a graph transform on local graphs of nearby points. RAHT \cite{dequeiroz2016raht} merges neighboring voxels of an octree step by step, and Pavez et al. \cite{pavez2020ragft} combine the two ideas in a region-adaptive graph transform. The decoder builds the same transform from the decoded positions, so the transform is not sent.

The closest setting is the work of Pavez et al. \cite{pavez2018polygonclouds} on dynamic polygon clouds, which are sets of triangles that do not have to form a mesh. They code the colors of points on the decoded triangles with RAHT. The color of such a point is a sample of a captured surface. In contrast, a trained triangle has 48 SH coefficients and a softness parameter that are optimized for the rendered images, and triangles that overlap in space can have different values. It is therefore not clear in advance that neighboring triangles have similar attributes.

For Gaussians, MesonGS applies RAHT to opacity, scale, rotation, and the SH coefficients of degree 0 \cite{xie2024mesongs}, and later work improves this coding \cite{gallina2026raht}. GGSC \cite{yang2024ggsc} applies a graph transform to local groups of Gaussians, and L-GGSC \cite{kuwabara2025lggsc} replaces its fixed graph operator with a parameterized one. Sridhara et al. \cite{sridhara2025ralhe} learn a hierarchical representation of the attributes on the octree of the voxelized geometry. We therefore use RAHT and graph transforms as existing tools. The proposed codec applies RAHT to the SH coefficients of all degrees, and we measure how much of its gain on trained triangles depends on the decoded geometry and on the octree.

\subsection{Other Triangle Representations}
\label{sec:rw-triangles}
Several other methods optimize triangles through differentiable rendering. Triangle Splatting+ \cite{held2025trianglesplattingplus} trains opaque triangles that standard graphics engines can draw directly, and 2D Triangle Splatting \cite{sheng2025triangle2d} and MeshSplatting \cite{held2026meshsplatting} train triangle meshes. Deformable Triangle Splatting \cite{jimenez2026deformable} moves the boundary of each triangle with learnable displacements, Elastic Triangle Splatting \cite{shi2026elastic} changes the kernel that is used in the optimization, and DiffSoup \cite{tojo2026diffsoup} uses a small number of triangles with neural textures. These methods change the representation or its training, while the proposed codec compresses a trained model of the original Triangle Splatting.

\section{Method}
\label{sec:method}

\subsection{Representation and Overview}
\label{sec:representation}
A trained triangle is stored with 59 numbers: nine vertex coordinates, 48 SH coefficients, the opacity, and the parameter $\sigma$, which controls how soft its edges are \cite{held2026trianglesplatting}. In 32-bit floats, this takes 236 bytes per triangle, which is the uncompressed size in this paper. The compressed size is
\begin{equation}
R=R_{\mathrm{geometry}}+R_{\mathrm{appearance}}+R_{\mathrm{opacity}}+R_{\mathrm{header}},
\label{eq:rate}
\end{equation}
where the appearance consists of the SH coefficients and $\sigma$. Every compression ratio is the uncompressed size divided by $R$, i.e., it uses the complete file.

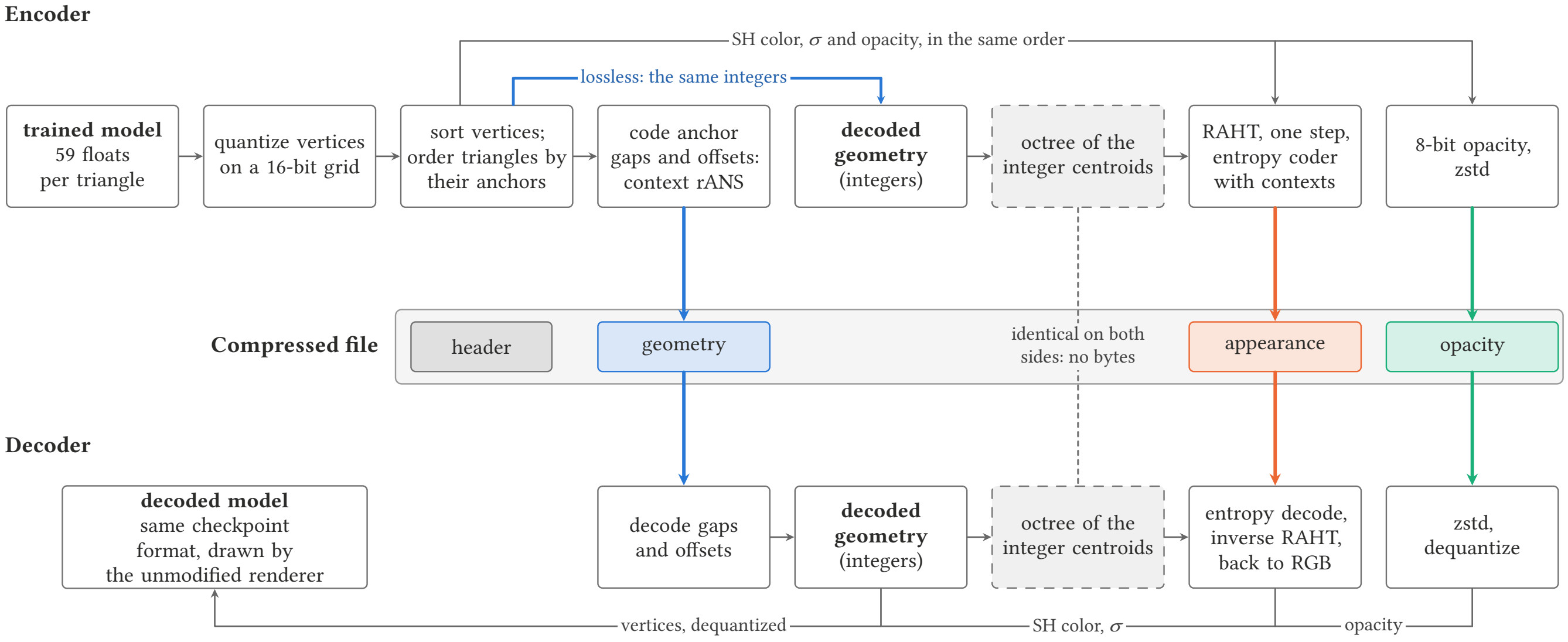
\begin{figure*}[t]
\centering
\begin{tikzpicture}[dia, x=1cm, y=1cm]
\tikzset{b/.style={box, text width=1.80cm, minimum height=11.5mm}, bd/.style={derived, text width=1.80cm, minimum height=11.5mm}}
\foreach \i in {1,...,8} \coordinate (c\i) at ({1.03+(\i-1)*2.225},0);
\node[b] (e1) at (c1) {\textbf{trained model}\\ 59 floats per triangle};
\node[b] (e2) at (c2) {quantize vertices\\ on a 16-bit grid};
\node[b] (e3) at (c3) {sort vertices;\\ order triangles by\\ their anchors};
\node[b] (e4) at (c4) {code anchor gaps and offsets:\\ context rANS};
\node[b] (e5) at (c5) {\textbf{decoded}\\ \textbf{geometry}\\ (integers)};
\node[bd] (e6) at (c6) {octree of the\\ integer centroids};
\node[b] (e7) at (c7) {RAHT, one step,\\ entropy coder\\ with contexts};
\node[b] (e8) at (c8) {8-bit opacity,\\ zstd};
\draw[flow] (e1)--(e2); \draw[flow] (e2)--(e3); \draw[flow] (e3)--(e4); \draw[flow] (e5)--(e6); \draw[flow] (e6)--(e7);
\draw[flow, geomc, line width=0.9pt] ([xshift=3mm]e3.north) -- ++(0,0.30) -| (e5.north);
\node[lab, fill=white, text=geomc!80!black] at ($(e4.north)+(0,0.30)$) {lossless: the same integers};
\draw[flow] ([xshift=-3mm]e3.north) -- ++(0,0.72) -| (e7.north);
\draw[flow] ($(e7.north)+(0,0.72)$) -| (e8.north);
\node[lab, fill=white] at ($(e5.north)+(0.2,0.72)$) {SH color, $\sigma$ and opacity, in the same order};
\begin{scope}[yshift=-2.15cm]
  \draw[rounded corners=2pt, fill=black!4, draw=black!40, line width=0.45pt] (4.45,-0.42) rectangle (17.63,0.42);
  \node[box, fill=black!12, text width=1.45cm, minimum height=5.6mm] (h) at (5.42,0) {header};
  \node[box, draw=geomc, fill=geomc!18, text width=1.80cm, minimum height=5.6mm] (g) at (c4 |- 0,0) {geometry};
  \node[box, draw=appc, fill=appc!18, text width=1.80cm, minimum height=5.6mm] (a) at (c7 |- 0,0) {appearance};
  \node[box, draw=opac, fill=opac!18, text width=1.80cm, minimum height=5.6mm] (o) at (c8 |- 0,0) {opacity};
  \node[lab, align=center] (z) at ($(c5 |- 0,0)!0.5!(c6 |- 0,0)$) {};
\end{scope}
\draw[gseg] (e4)--(g); \draw[aseg] (e7)--(a); \draw[oseg] (e8)--(o);
\begin{scope}[yshift=-4.3cm]
  \node[b] (d4) at (c4 |- 0,0) {decode gaps\\ and offsets};
  \node[b] (d5) at (c5 |- 0,0) {\textbf{decoded}\\ \textbf{geometry}\\ (integers)};
  \node[bd] (d6) at (c6 |- 0,0) {octree of the\\ integer centroids};
  \node[b] (d7) at (c7 |- 0,0) {entropy decode,\\ inverse RAHT,\\ back to RGB};
  \node[b] (d8) at (c8 |- 0,0) {zstd,\\ dequantize};
  \node[b, text width=3.3cm] (d1) at ($(c1 |- 0,0)!0.62!(c2 |- 0,0)$) {\textbf{decoded model}\\ same checkpoint format, drawn by\\ the unmodified renderer};
\end{scope}
\draw[gseg] (g)--(d4); \draw[aseg] (a)--(d7); \draw[oseg] (o)--(d8);
\draw[flow] (d4)--(d5); \draw[flow] (d5)--(d6); \draw[flow] (d6)--(d7);
\coordinate (bus) at ($(d1.south)+(0,-0.42)$);
\draw[black!60, line width=0.5pt] (d5.south) -- (d5.south |- bus) (d7.south) -- (d7.south |- bus) (d8.south) -- (d8.south |- bus);
\draw[flow] (d8.south |- bus) -- (bus) -- (d1.south);
\node[lab, fill=white] at ($(d5.south |- bus)+(-2.0,0)$) {vertices, dequantized};
\node[lab, fill=white] at ($(d6.south |- bus)+(0,0)$) {SH color, $\sigma$};
\node[lab, fill=white] at ($(d7.south |- bus)!0.5!(d8.south |- bus)$) {opacity};
\draw[black!55, line width=0.6pt, dash pattern=on 1.4pt off 1.6pt] (e6)--(d6);
\node[lab, fill=black!4, align=center] at (c6 |- g) {identical on both\\ sides: no bytes};
\node[head, anchor=west] at (0,1.62) {Encoder};
\node[head, anchor=east] at (4.3,-2.15) {Compressed file};
\node[head, anchor=west] at (0,-3.25) {Decoder};
\end{tikzpicture}
\caption{The codec. The encoder quantizes the vertices, stores the triangles in the Morton order of their anchors, and codes the geometry. Both sides hold the same integer vertices and build the same octree from their centroids, which RAHT uses to code SH color and $\sigma$. The file contains neither the octree nor the order of the triangles.}
\label{fig:pipeline}
\Description{Three rows. The encoder row runs from the trained model through quantization, ordering, geometry coding, dequantization, the centroid octree, RAHT and opacity coding. The file row holds a header and the geometry, appearance and opacity segments. The decoder row decodes the geometry, builds the same octree, inverts the appearance and opacity segments and assembles the model.}
\end{figure*}

Figure~\ref{fig:pipeline} depicts the codec, and Algorithm~\ref{alg:encode} lists the steps of the encoder. The vertices are quantized to integers and coded first. The decoder reads back exactly these integers, which are called the decoded geometry in this paper. Both sides then build the same octree from the decoded geometry, and the appearance is transformed on it. Quantization is the only lossy step.

\begin{algorithm}[t]
\caption{Encoding a trained model}
\label{alg:encode}
\small
\begin{algorithmic}[1]
\Require vertices $V$, SH color, $\sigma$, opacity; depth $b$; step $\Delta$
\Ensure one file with a header and three segments
\State $Q \gets$ quantize $V$ to $b$ bits per coordinate in the scene's bounding box
\For{each axis $a\in\{x,y,z\}$}\label{l:axis}
  \State $Q_a\gets Q$ with the vertices of every triangle sorted by axis $a$
  \State anchor $A\gets$ first vertex; offsets $\gets B-A,\; C-A$
  \State $\pi_a\gets$ order of the triangles by the Morton code of $A$
  \State $G_a\gets$ gaps between anchor codes and offsets in the order $\pi_a$, coded with context rANS
\EndFor
\State $a^*\gets$ axis with the smallest $G_a$; write $G_{a^*}$ \Comment{geometry segment}
\State apply $\pi_{a^*}$ to $Q_{a^*}$, SH color, $\sigma$, and opacity\label{l:permute}
\State $T\gets$ octree of the integer centroids of $Q_{a^*}$ \Comment{as in the decoder}
\State rotate SH color to one gray and two chroma axes; split by degree
\For{each sub-attribute $X$ (gray and chroma per degree, $\sigma$)}
  \State $c\gets\mathrm{RAHT}_T(X)$; \; $s\gets\mathrm{round}(c/\Delta)$
  \State write $\Delta$ and $s$ with one of four lossless coders \Comment{smallest estimate}
\EndFor \Comment{appearance segment}
\State quantize opacity to 8 bits and compress with zstd \Comment{opacity segment}
\end{algorithmic}
\end{algorithm}

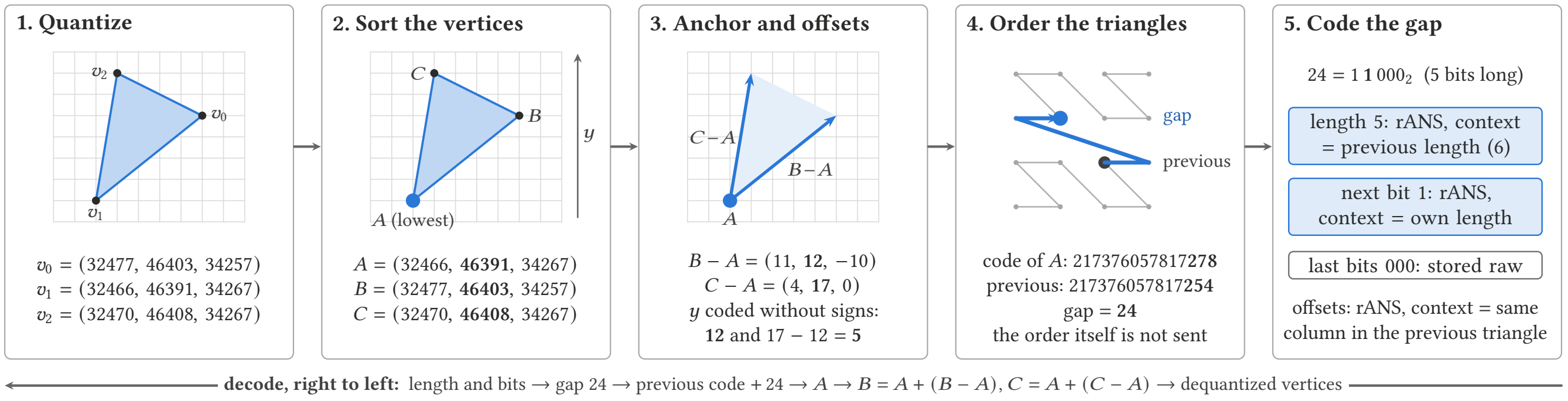
\begin{figure*}[t]
\centering
\begin{tikzpicture}[dia, x=1cm, y=1cm]
\tikzset{num/.style={font=\fontsize{6.6}{8}\selectfont, inner sep=0pt, align=center}}
\foreach \i/\t in {0/1. Quantize,1/2. Sort the vertices,2/3. Anchor and offsets,3/4. Order the triangles,4/5. Code the gap} {
  \draw[draw=black!35, rounded corners=2pt, line width=0.4pt] ({\i*3.58},0) rectangle ({\i*3.58+3.26},4.0);
  \node[head, anchor=north west] at ({\i*3.58+0.08},3.94) {\t};
}
\foreach \i in {0,...,3} \draw[flow, line width=0.8pt] ({\i*3.58+3.27},2.4) -- ({\i*3.58+3.57},2.4);
\begin{scope}[shift={(0.55,1.55)}]
  \draw[black!14, line width=0.3pt, step=0.24] (0,0) grid (2.16,1.92);
  \coordinate (p0) at (1.68,1.2); \coordinate (p1) at (0.48,0.24); \coordinate (p2) at (0.72,1.68);
  \fill[geomc!30] (p0)--(p1)--(p2)--cycle; \draw[geomc, line width=0.7pt] (p0)--(p1)--(p2)--cycle;
  \node[vtx, label={[lab]right:$v_0$}] at (p0) {}; \node[vtx, label={[lab]below:$v_1$}] at (p1) {}; \node[vtx, label={[lab]left:$v_2$}] at (p2) {};
\end{scope}
\node[num] at (1.63,0.78) {$v_0=(32477,\,46403,\,34257)$\\ $v_1=(32466,\,46391,\,34267)$\\ $v_2=(32470,\,46408,\,34267)$};
\begin{scope}[shift={(4.13,1.55)}]
  \draw[black!14, line width=0.3pt, step=0.24] (0,0) grid (2.16,1.92);
  \coordinate (p0) at (1.68,1.2); \coordinate (p1) at (0.48,0.24); \coordinate (p2) at (0.72,1.68);
  \fill[geomc!30] (p0)--(p1)--(p2)--cycle; \draw[geomc, line width=0.7pt] (p0)--(p1)--(p2)--cycle;
  \draw[flow] (2.34,0.05) -- node[lab, right] {$y$} (2.34,1.9);
  \node[vtx, label={[lab]right:$B$}] at (p0) {}; \node[circle, fill=geomc, inner sep=0pt, minimum size=4.6pt, label={[lab]below:$A$ (lowest)}] at (p1) {}; \node[vtx, label={[lab]left:$C$}] at (p2) {};
\end{scope}
\node[num] at (5.21,0.78) {$A=(32466,\,\mathbf{46391},\,34267)$\\ $B=(32477,\,\mathbf{46403},\,34257)$\\ $C=(32470,\,\mathbf{46408},\,34267)$};
\begin{scope}[shift={(7.71,1.55)}]
  \draw[black!14, line width=0.3pt, step=0.24] (0,0) grid (2.16,1.92);
  \coordinate (p0) at (1.68,1.2); \coordinate (p1) at (0.48,0.24); \coordinate (p2) at (0.72,1.68);
  \fill[geomc!12] (p0)--(p1)--(p2)--cycle;
  \draw[-{Stealth[length=4pt]}, geomc, line width=1pt] (p1)-- node[lab, below right] {$B\!-\!A$} (p0); \draw[-{Stealth[length=4pt]}, geomc, line width=1pt] (p1)-- node[lab, left] {$C\!-\!A$} (p2);
  \node[circle, fill=geomc, inner sep=0pt, minimum size=4.6pt, label={[lab]below:$A$}] at (p1) {};
\end{scope}
\node[num] at (8.79,0.70) {$B-A=(11,\,\mathbf{12},\,-10)$\\ $C-A=(4,\,\mathbf{17},\,0)$\\ $y$ coded without signs:\\ $\mathbf{12}$ and $17-12=\mathbf{5}$};
\begin{scope}[shift={(11.42,1.72)}]
  \foreach \q/\qx/\qy in {0/0/0,1/1/0,2/0/1,3/1/1} \foreach \r/\rx/\ry in {0/0/0,1/1/0,2/0/1,3/1/1}
     \pgfmathtruncatemacro{\n}{4*\q+\r} \coordinate (z\n) at ({(2*\qx+\rx)*0.5},{(2*\qy+\ry)*0.5});
  \draw[black!30, line width=0.5pt] (z0)\foreach \n in {1,...,15} {--(z\n)};
  \foreach \n in {0,...,15} \fill[black!35] (z\n) circle (0.8pt);
  \fill[black!75] (z6) circle (2pt); \fill[geomc] (z9) circle (2.4pt);
  \draw[geomc, line width=1.3pt, -{Stealth[length=4pt]}] (z6)--(z7)--(z8)--(z9);
  \node[lab, anchor=west] at (1.62,0.5) {previous}; \node[lab, anchor=west, text=geomc!80!black] at (1.62,1.0) {gap};
\end{scope}
\node[num] at (12.37,0.70) {code of $A$: $217376057817\mathbf{278}$\\ previous: $217376057817\mathbf{254}$\\ gap $=\mathbf{24}$\\ the order itself is not sent};
\begin{scope}[shift={(14.42,0)}]
  \node[num] at (1.51,3.2) {$24 = 1\,\mathbf{1}\,000_2$ \ (5 bits long)};
  \node[box, draw=geomc, fill=geomc!15, text width=2.72cm] at (1.51,2.52) {length $5$: rANS, context $=$ previous length ($6$)};
  \node[box, draw=geomc, fill=geomc!15, text width=2.72cm] at (1.51,1.72) {next bit $1$: rANS,\\ context $=$ own length};
  \node[box, text width=2.72cm] at (1.51,1.06) {last bits $000$: stored raw};
  \node[num] at (1.51,0.42) {offsets: rANS, context $=$ same\\ column in the previous triangle};
\end{scope}
\draw[flow, line width=0.8pt] (17.58,-0.30) -- (0,-0.30);
\node[lab, fill=white, inner sep=2pt] at (8.79,-0.30) {\textbf{decode, right to left:}\ \ length and bits $\rightarrow$ gap $24$ $\rightarrow$ previous code $+\,24$ $\rightarrow$ $A$ $\rightarrow$ $B=A+(B-A)$, $C=A+(C-A)$ $\rightarrow$ dequantized vertices};
\end{tikzpicture}
\caption{The geometry coder on one real triangle of \textit{truck} (16 bits, sort axis $y$). The vertex sort makes both $y$ offsets non-negative, so they need no sign, and the Morton order turns a 48-bit anchor code into a gap of 24. The drawings are schematic, and the integers are those of the codec.}
\label{fig:geometry-example}
\Description{Five panels. A triangle's three vertices become integers, are sorted by y, become an anchor and two offsets, the anchor's Morton code is compared with the previous triangle's to give a gap of 24, and the gap is coded as a length, one modeled bit and three raw bits. An arrow below shows the decoder running the steps in reverse.}
\end{figure*}

\subsection{Geometry}
\label{sec:geometry-codec}
\subsubsection{Vertex quantization}
Each coordinate $v$ is quantized on a uniform grid over the bounding box of the scene as
\begin{equation}
q(v)=\mathrm{round}\left[(2^b-1)\,\frac{v-v_{\min}}{v_{\max}-v_{\min}}\right],
\label{eq:vertex-quantization}
\end{equation}
where $v_{\min}$ and $v_{\max}$ are the bounds of its axis and $b$ is the number of bits per coordinate. The main evaluation uses $b=16$, and Appendix~\ref{app:sensitivity} reports lower depths.

\subsubsection{Vertex sort, anchor and offsets}
The order of the three vertices of a triangle, and of the triangles in the model, has no measurable effect on the rendered image, so the codec is free to change both. The vertices of every triangle are sorted along one axis. The first vertex is the anchor $A$, and the other two are replaced by their offsets from it, i.e., $(A,B,C)\rightarrow(A,\;B-A,\;C-A)$. On the sort axis, both offsets are then non-negative and ordered, which saves their signs (Figure~\ref{fig:geometry-example}). The encoder tries the three axes and keeps the one with the smallest geometry segment.

\subsubsection{Canonical Morton order}
The triangles are sorted by the Morton code of the anchor, which interleaves the bits of its three integer coordinates. All attributes are moved to the same order before they are coded (line~\ref{l:permute} of Algorithm~\ref{alg:encode}). The decoder returns the triangles in this order, so no permutation is sent. For comparison, a uniformly random order of the triangles would cost about 20 bits per triangle.

\subsubsection{Entropy coding}
In the Morton order, the anchor codes never decrease, and the codec stores the gap between consecutive codes. The bit length of a gap is coded in the context of the bit length of the previous gap. The offsets form six columns, one per offset and axis, and the high bits of each value are coded in the context of their magnitude in the previous triangle. Consecutive triangles are usually neighbors in space, so they tend to have a similar size. The symbols are coded with static range asymmetric numeral systems (rANS) \cite{duda2013ans}, and the low bits are stored without modeling. Appendix~\ref{app:format} lists the exact conventions.

\begin{figure*}[t]
\centering
\input{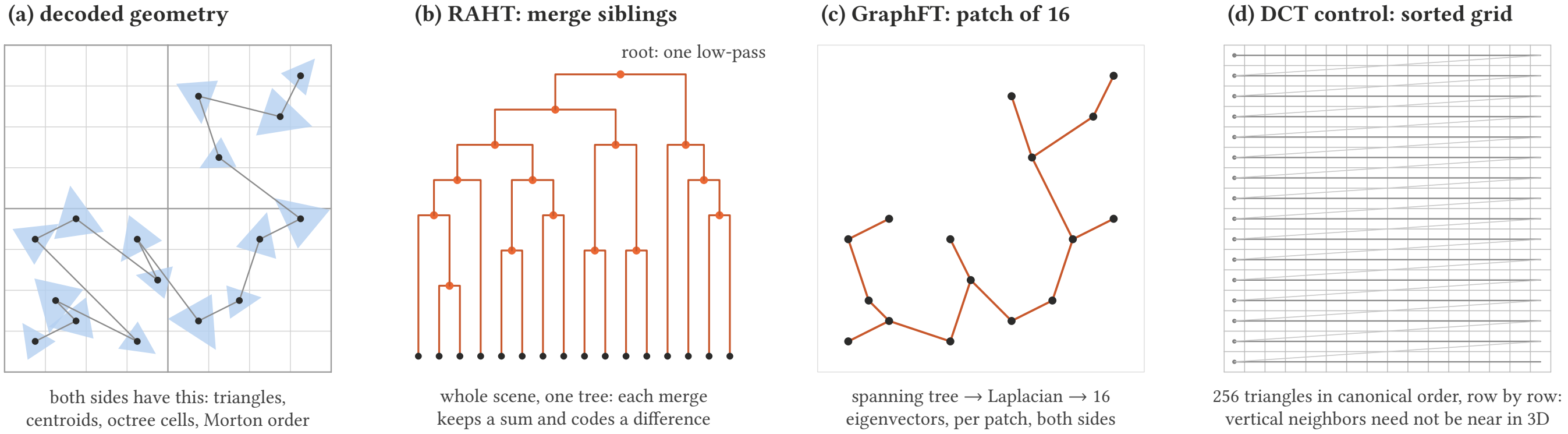}
\begin{tikzpicture}[dia, x=1cm, y=1cm]
\def\u{0.232}
\foreach \x/\t in {0/(a) decoded geometry,4.62/(b) RAHT: merge siblings,9.24/(c) GraphFT: patch of 16,13.86/(d) DCT control: sorted grid} \node[head, anchor=west] at (\x,4.05) {\t};
\begin{scope}
  \draw[black!16, line width=0.3pt, step=2*\u] (0,0) grid (16*\u,16*\u);
  \draw[black!38, line width=0.45pt, step=8*\u] (0,0) grid (16*\u,16*\u);
  \foreach \i/\x/\y in \supportpoints {
    \pgfmathsetmacro{\a}{mod(\i*67,360)} \pgfmathsetmacro{\r}{1.0+0.5*mod(\i,3)/2}
    \pgfmathsetmacro{\px}{\r*cos(\a)} \pgfmathsetmacro{\py}{\r*sin(\a)} \pgfmathsetmacro{\qx}{1.1*\r*cos(\a+125)} \pgfmathsetmacro{\qy}{1.1*\r*sin(\a+125)}
    \fill[geomc!35, opacity=0.8] ({(\x+0.5+\px)*\u},{(\y+0.5+\py)*\u}) -- ({(\x+0.5+\qx)*\u},{(\y+0.5+\qy)*\u}) -- ({(\x+0.5-\px-\qx)*\u},{(\y+0.5-\py-\qy)*\u}) -- cycle;
    \coordinate (P\i) at ({(\x+0.5)*\u},{(\y+0.5)*\u});
  }
  \draw[black!45, line width=0.45pt] (P0) \foreach \i in {1,...,15} { -- (P\i)};
  \foreach \i in {0,...,15} \fill[ink] (P\i) circle (1.1pt);
  \node[lab, align=center] at (8*\u,-0.42) {both sides have this: triangles,\\ centroids, octree cells, Morton order};
\end{scope}
\begin{scope}[xshift=4.62cm]
  \def\s{0.236} \def\h{0.40}
  \foreach \xa/\ha/\xb/\hb/\hh in \supportmerges {
    \draw[appc!85!black, line width=0.6pt] ({(\xa+0.35)*\s},{0.18+\ha*\h}) -- ({(\xa+0.35)*\s},{0.18+\hh*\h}) -- ({(\xb+0.35)*\s},{0.18+\hh*\h}) -- ({(\xb+0.35)*\s},{0.18+\hb*\h});
    \fill[appc] ({((\xa+\xb)/2+0.35)*\s},{0.18+\hh*\h}) circle (1.3pt);
  }
  \foreach \i in {0,...,15} \fill[ink] ({(\i+0.35)*\s},0.18) circle (1.1pt);
  \node[lab, anchor=west] at (2.35,3.62) {root: one low-pass};
  \node[lab, align=center] at (1.85,-0.42) {whole scene, one tree: each merge\\ keeps a sum and codes a difference};
\end{scope}
\begin{scope}[xshift=9.24cm]
  \draw[black!12, line width=0.3pt] (0,0) rectangle (16*\u,16*\u);
  \foreach \i/\x/\y in \supportpoints \coordinate (Q\i) at ({(\x+0.5)*\u},{(\y+0.5)*\u});
  \foreach \i/\j in \supportedges \draw[appc!85!black, line width=0.7pt] (Q\i)--(Q\j);
  \foreach \i in {0,...,15} \fill[ink] (Q\i) circle (1.3pt);
  \node[lab, align=center] at (8*\u,-0.42) {spanning tree $\rightarrow$ Laplacian $\rightarrow$ 16\\ eigenvectors, per patch, both sides};
\end{scope}
\begin{scope}[xshift=13.86cm]
  \draw[black!25, line width=0.3pt, step=\u] (0,0) grid (16*\u,16*\u);
  \foreach \r in {0,...,15} {\fill[black!50] (0.5*\u,{(15.5-\r)*\u}) circle (0.7pt); \draw[black!45, line width=0.45pt] (0.5*\u,{(15.5-\r)*\u}) -- (15.5*\u,{(15.5-\r)*\u});}
  \foreach \r in {0,...,14} \draw[black!22, line width=0.3pt] (15.5*\u,{(15.5-\r)*\u}) -- (0.5*\u,{(14.5-\r)*\u});
  \node[lab, align=center] at (8*\u,-0.42) {256 triangles in canonical order, row by row:\\ vertical neighbors need not be near in 3D};
\end{scope}
\end{tikzpicture}
\caption{Where each transform gets its support. (a) Both sides hold the decoded triangles. (b) RAHT merges sibling cells of one octree over the whole scene. (c) GraphFT builds a spanning tree in patches of 16 neighbors. (d) The DCT control uses only the canonical order. The drawing is a schematic in 2D.}
\label{fig:support}
\Description{Four panels: triangles with centroids in a quadtree, a binary merge tree over sixteen leaves, a spanning tree over the sixteen centroids, and a sixteen by sixteen grid filled row by row.}
\end{figure*}

\subsection{Appearance}
\label{sec:appearance-codec}
\subsubsection{Color frame}
The SH coefficients of the red, green, and blue channels are rotated to one gray axis and two chroma axes. The rotation is orthonormal, so the squared error in this frame is equal to the squared error in RGB. The coefficients are then separated by SH degree into a gray group and a chroma group. With $\sigma$, this gives nine sub-attributes per scene, which are coded one after another.

\subsubsection{Support from decoded geometry}
The support of a transform defines which triangles are transformed together (Figure~\ref{fig:support}). The codec computes the centroid of every decoded triangle, rounds it to the 16-bit grid, and places the centroids in an octree. Triangles whose centroids fall in the same voxel are separated by their order, so every triangle is its own leaf, and no two triangles are averaged into one value. The anchors therefore define the order in which the triangles are stored, and the centroids define the tree on which their appearance is transformed.

\begin{figure}[t]
\centering
\resizebox{\columnwidth}{!}{
\begin{tikzpicture}[dia, x=1cm, y=1cm]
\tikzset{val/.style={box, minimum width=9.5mm, minimum height=4.6mm}, low/.style={box, fill=black!5, align=center}, hi/.style={box, draw=appc, fill=appc!16, minimum height=4.6mm}}
\foreach \i/\x/\v in {1/0.48/0.50,2/1.60/0.42,3/3.78/0.30,4/5.00/0.10,5/6.40/0.14} \node[val] (x\i) at (\x,0) {\v};
\draw[decorate, decoration={brace, amplitude=3pt}, black!55] (0.0,0.32) -- node[lab, above=3pt] {same voxel} (2.08,0.32);
\node[lab, anchor=west] at (7.0,0) {input};
\node[low] (m1) at (0.98,-1.05) {$l=0.651$, $w=2$}; \node[hi] (h1) at (2.72,-1.05) {$h=-0.057$};
\node[low] (m2) at (2.0,-2.1) {$l=0.704$, $w=3$}; \node[hi] (h2) at (3.85,-2.1) {$h=-0.131$};
\node[low] (m3) at (5.7,-1.05) {$l=0.170$, $w=2$}; \node[hi] (h3) at (7.45,-1.05) {$h=0.028$};
\node[low] (r) at (4.4,-3.15) {root $l=0.653$, $w=5$}; \node[hi] (h4) at (6.5,-3.15) {$h=-0.314$};
\draw[flow] (x1)--(m1); \draw[flow] (x2)--(m1); \draw[flow] (m1)--(m2); \draw[flow] (x3) to[out=-95,in=35] ($(m2.north)+(0.6,0)$); \draw[flow] (x4)--(m3); \draw[flow] (x5)--(m3); \draw[flow] (m2)--(r); \draw[flow] (m3)--(r);
\foreach \a/\b in {m1/h1,m2/h2,m3/h3,r/h4} \draw[appc, line width=0.5pt] (\a)--(\b);
\foreach \i/\c/\q in {0/0.653/4,1/-0.314/-2,2/-0.131/-1,3/0.028/0,4/-0.057/0} {
  \node[hi, minimum width=10.5mm] (c\i) at ({0.65+\i*1.3},-4.2) {$\c$};
  \node[val, minimum width=10.5mm] (q\i) at ({0.65+\i*1.3},-4.95) {$\q$};
  \draw[flow] (c\i)--(q\i);
}
\node[lab, anchor=west, align=left] at (6.65,-4.2) {coded coarse\\ to fine};
\node[lab, anchor=west, align=left] at (6.65,-4.95) {divide by the step\\ $0.15$ and round};
\foreach \i/\x/\v in {1/0.48/0.439,2/1.60/0.439,3/3.78/0.255,4/5.00/0.104,5/6.40/0.104} \node[val, draw=geomc, fill=geomc!10] (y\i) at (\x,-6.1) {\v};
\node[lab, anchor=west] at (7.0,-6.1) {decoded};
\draw[flow, line width=0.8pt] (3.25,-5.25) -- (3.25,-5.82);
\node[lab, anchor=west] at (3.4,-5.54) {same tree, inverse rotations, root to leaves};
\end{tikzpicture}}
\caption{RAHT on five leaves, forward and back. Each merge is a weighted rotation that passes a sum $l$ up the tree and codes a difference $h$. At one step, small differences between neighbors round to zero.}
\label{fig:raht-example}
\Description{Five input values merge pairwise into one root value and four differences. The five coefficients are divided by the step and rounded to 4, -2, -1, 0 and 0. The inverse gives values close to the input.}
\end{figure}
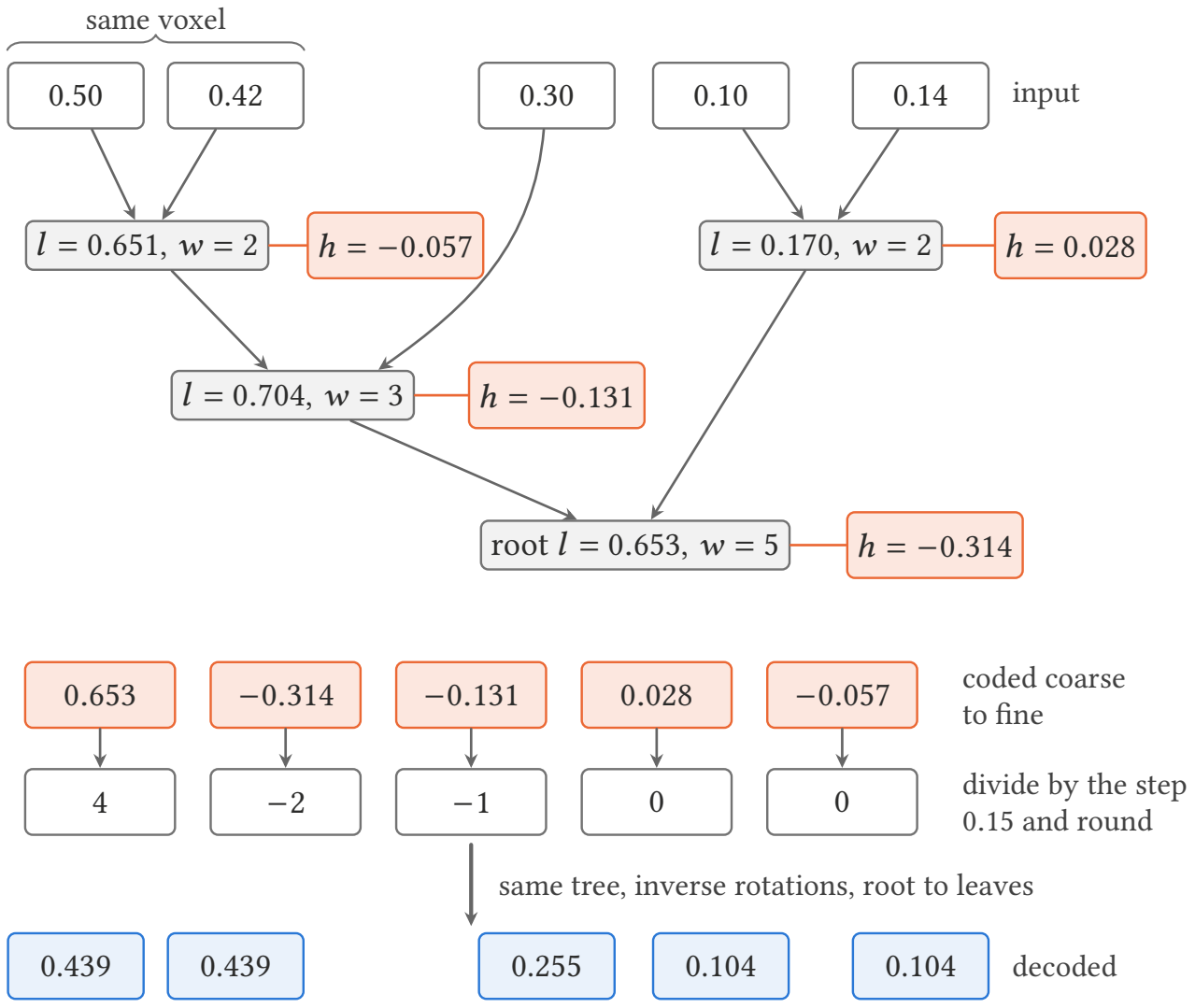

\subsubsection{Region-adaptive hierarchical transform}
RAHT \cite{dequeiroz2016raht} merges the leaves of the octree step by step up to the root. Each eight-way split is taken one axis at a time, so a merge has at most two siblings. Two siblings with the leaf counts $w_1$ and $w_2$ and the values $l_1$ and $l_2$ are merged as
\begin{equation}
\begin{bmatrix} l\\ h\end{bmatrix}=\frac{1}{\sqrt{w_1+w_2}}\begin{bmatrix}\sqrt{w_1}&\sqrt{w_2}\\ -\sqrt{w_2}&\sqrt{w_1}\end{bmatrix}\begin{bmatrix} l_1\\ l_2\end{bmatrix}.
\label{eq:raht}
\end{equation}
The value $l$ moves up the tree, and the difference $h$ is coded. If neighboring triangles have similar attributes, most differences are small and round to zero, as in the example with five leaves in Figure~\ref{fig:raht-example}. Since every merge is a rotation, the squared error in the coefficients is equal to the squared error in the attributes.

\subsubsection{Quantization and entropy coding}
Every coefficient $c$ is quantized with one uniform step $\Delta$ as $s=\mathrm{round}(c/\Delta)$. The step is the only setting that changes along a rate--distortion curve of the codec. Each sub-attribute is coded with four lossless coders, and the one with the smallest estimated size is kept (Appendix~\ref{app:format}). This is a context-adaptive binary arithmetic coder in 113 of the 117 cases on the 13 scenes at $\Delta=0.15$. Its contexts are the level in the tree, the magnitude of the previous node at this level and, for chroma, the magnitude of the gray coefficient at the same node.

\subsubsection{Simpler trees}
\label{sec:simpler-trees}
Two other trees test how much the octree of the centroids contributes. Both keep the merge rule of Equation~\ref{eq:raht} and change only which triangles are merged. The first one is an octree of the anchors. The second one is called the pair tree. It merges the triangles $2i$ and $2i+1$ of the Morton order, then consecutive pairs, and so on. It reads no coordinates after the sort, and its only link to the geometry is the order of the triangles.

\subsubsection{Alternative transforms}
Two other transforms are compared with RAHT. The first one is a graph Fourier transform on small patches, which is called GraphFT in this paper. Each patch holds 16 neighboring triangles, the Euclidean minimum spanning tree of their centroids defines the graph, and the eigenvectors of its Laplacian define the transform. The decoder rebuilds the patches and their graphs, and it computes an eigendecomposition for every patch.

The second one is a discrete cosine transform (DCT) that uses only the Morton order. The values of each channel are written row by row into a nearly square image, and the DCT is applied to blocks of $16\times16$ values. It has one coefficient per sample, so it is called the DCT with matched degrees of freedom (DOF) in the figures. The DCT changes the basis and the layout of the values together, while the pair tree keeps the merge rule of RAHT and changes only its support.

\subsection{Opacity and Decoding}
\label{sec:container}
\label{sec:decoding}
The opacity is quantized to 8 bits as a logit and compressed with Zstandard, since it takes only 5--8\% of the file at the fixed step. The header holds the quantizer settings.

The decoder decodes the integer vertices, rebuilds the octree, decodes and inverts the transform of each sub-attribute, and rotates the color back to RGB (Algorithm~\ref{alg:decode} in the appendix). The output is a standard checkpoint for the original renderer, with the triangles and their vertices in canonical order. Rebuilding the octree takes 19--27\% of the decoding time of the evaluated code and 5--7\% with a leaner routine (Section~\ref{sec:runtime}).

\section{Experiments}
\label{sec:results}

\begin{table}[t]
\centering
\caption{The 13 trained scenes: triangles in millions, uncompressed size in MiB, number of held-out test views, and the uncompressed model's quality on them.}
\label{tab:scenes}
\small
\setlength{\tabcolsep}{4pt}
\begin{tabular}{@{}lrrrrrr@{}}
\toprule
scene & triangles & MiB & views & PSNR & SSIM & LPIPS \\
\midrule
\multicolumn{7}{@{}l}{\emph{Mip-NeRF 360}} \\
bicycle & 3.86 & 867.9 & 25 & 24.52 & 0.737 & 0.225 \\
bonsai & 3.20 & 720.7 & 37 & 32.17 & 0.949 & 0.143 \\
counter & 3.54 & 795.9 & 30 & 28.93 & 0.914 & 0.157 \\
flowers & 3.89 & 874.6 & 22 & 20.51 & 0.584 & 0.316 \\
garden & 3.88 & 873.1 & 24 & 26.96 & 0.849 & 0.122 \\
kitchen & 3.41 & 766.6 & 35 & 30.91 & 0.931 & 0.111 \\
room & 3.36 & 757.3 & 39 & 31.03 & 0.930 & 0.163 \\
stump & 3.91 & 880.7 & 16 & 25.95 & 0.743 & 0.244 \\
treehill & 3.88 & 873.1 & 18 & 21.64 & 0.594 & 0.320 \\
\midrule
\multicolumn{7}{@{}l}{\emph{Tanks and Temples}} \\
train & 3.49 & 784.9 & 38 & 21.15 & 0.821 & 0.183 \\
truck & 2.78 & 625.0 & 32 & 24.98 & 0.890 & 0.105 \\
\midrule
\multicolumn{7}{@{}l}{\emph{Deep Blending}} \\
drjohnson & 3.67 & 825.1 & 33 & 28.81 & 0.891 & 0.250 \\
playroom & 3.73 & 838.5 & 29 & 29.08 & 0.891 & 0.234 \\
\bottomrule
\end{tabular}
\par\smallskip
\footnotesize LPIPS uses the VGG network. The uncompressed size counts 236 bytes per triangle.
\end{table}

\subsection{Setup}
\label{sec:protocol}
\subsubsection{Scenes and metrics}
The evaluation uses 13 scenes: nine from Mip-NeRF~360 \cite{barron2022mipnerf360}, two from Tanks and Temples \cite{knapitsch2017tanks}, and two from Deep Blending \cite{hedman2018deep} (Table~\ref{tab:scenes}). The models were trained with the original implementation of Triangle Splatting for 30{,}000 iterations with SH degree 3, and every eighth camera was held out. Each compressed file is decoded to a standard checkpoint and rendered with the original renderer. The image quality is measured against ground truth with PSNR, SSIM \cite{wang2004ssim}, and LPIPS \cite{zhang2018lpips}, averaged over the 16--39 test views of a scene. Unless one segment is named, the size is that of the complete file.

\subsubsection{Comparison protocol}
\label{sec:reading}
Codecs are compared at the same drop in PSNR from the uncompressed model. The target is 0.82~dB for Mip-NeRF~360, 0.38~dB for Tanks and Temples, and 0.12~dB for Deep Blending, which are the drops that GSICO reports for 3DGS models at its highest-quality setting (Section~IV-B.2 of \cite{martin2026gsico}). For each codec and scene, files with different appearance settings are rendered, and the size at the target is interpolated between the two nearest files on the Pareto frontier, with the logarithm of the size linear in the logarithm of the drop. When codecs are compared at the same size, the metrics are interpolated linearly in the logarithm of the size. No value is extrapolated, and we state where a method does not reach the target. Appendix~\ref{app:targets} gives the rules for drops of zero or less and for equal SSIM and LPIPS.

In the main evaluation, all codecs use 16-bit geometry. We also report files at one fixed step of 0.15 on every scene, which need no target and no interpolation. This step was selected in experiments with GraphFT that included rendered images of four of the scenes, and it was not tuned for RAHT.

A criterion that was fixed before the corresponding files were rendered or timed is called prespecified, and an analysis that was added after the main results were known is called post hoc. All averages and thresholds use unrounded values.

\begin{figure*}[t]
\centering
\includegraphics[width=0.93\textwidth]{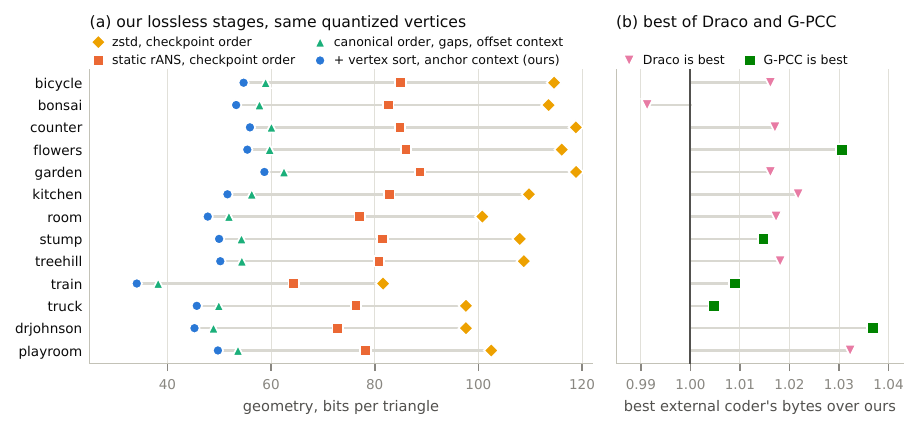}
\caption{Lossless geometry coding on identical quantized vertices (16 bits). (a) Bits per triangle after each stage of our coder. (b) The bytes of the best external coder over ours, on the same sorted integers. Below 1, the external coder is smaller. The size of G-PCC is estimated (Appendix~\ref{app:protocol}).}
\label{fig:geometry-coding}
\Description{Two dot plots with one row per scene. In the left plot, bits per triangle fall from zstd to static rANS to canonical order with gaps to the final coder. In the right plot, the best of Draco and G-PCC needs between 0.991 and 1.037 of our bytes.}
\end{figure*}

\subsection{Geometry}
\label{sec:geometry-results}
Figure~\ref{fig:geometry-coding}a shows the size of the geometry after each lossless stage of the coder. The complete coder needs 34--47\% fewer bytes than static rANS in checkpoint order and 51--58\% fewer than Zstandard. Most of this saving comes from the Morton order, and the vertex sort with the anchor context gives a further 6--11\%. After all stages, the nine coordinates of a triangle take 34--59 bits.

Draco and G-PCC were run on the same integers after the vertex sort, so both receive the anchors and the offsets of our codec. The better of the two needs 0.991--1.037 of our bytes (Figure~\ref{fig:geometry-coding}b), so the proposed coder is on par with the standard coders. The size of G-PCC is estimated from separate runs, because the software takes one 16-bit attribute value per point (Appendix~\ref{app:protocol}).

The precision of the vertices was varied on four scenes. At the same appearance step, 15 bits per coordinate loses more PSNR than 16 bits on all four. In addition, a different precision for the anchor and the offsets gives no gain. At equal file size, such split grids lose 0.017--0.335~dB more in all 20 tested pairs (Appendix~\ref{app:sensitivity}). Therefore, the codec uses one 16-bit grid for all vertices.

\begin{figure*}[t]
\centering
\includegraphics[width=0.93\textwidth]{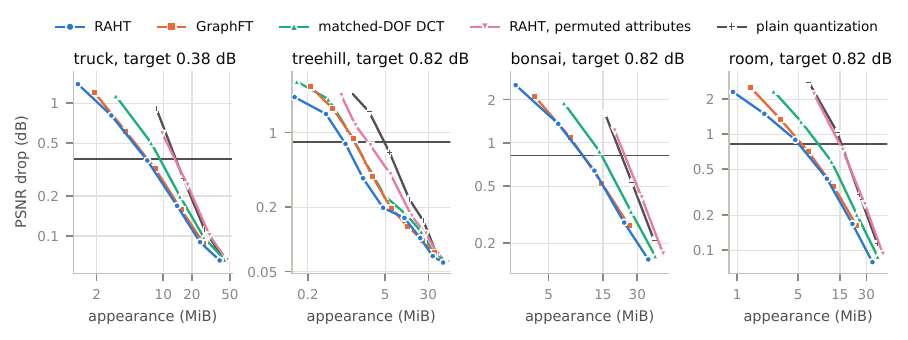}
\caption{PSNR drop of the rendered images against appearance bytes on four scenes, with 16-bit geometry in every file. The horizontal line is the target drop. RAHT with permuted attributes follows plain quantization on three of the four scenes, and it falls in between on \textit{treehill}. All methods use the same block Huffman coder, with one exception for GraphFT (Appendix~\ref{app:timing}).}
\label{fig:appearance-curves}
\Description{Four panels plotting PSNR drop against appearance size for plain quantization, RAHT with permuted attributes, the DCT control, GraphFT and RAHT. RAHT and GraphFT need the fewest bytes on every panel.}
\end{figure*}

\subsection{Appearance}
\label{sec:appearance-results}
\begin{table*}[t]
\centering
\caption{Appearance bytes at each dataset's target PSNR drop, over those of plain quantization, whose size is in the first column. Only the appearance segment is counted. All methods are swept over the same steps and use the block Huffman coder instead of the final entropy stage of the codec, with one exception for GraphFT (Appendix~\ref{app:timing}). Only GraphFT scales the step with the graph frequency. ``Aligned'' is the transform as it is used in a codec. ``Permuted'' keeps the transform, the steps, and the coder, but one random permutation moves the attributes to other triangles before the transform.}
\label{tab:transforms}
\small
\setlength{\tabcolsep}{4pt}
\begin{tabular}{@{}lrrrrrr@{}}
\toprule
 & plain & \multicolumn{2}{c}{RAHT} & \multicolumn{2}{c}{GraphFT} & \\ \cmidrule(lr){3-4} \cmidrule(lr){5-6}
scene & MiB & aligned & permuted & aligned & permuted & DCT \\
\midrule
\multicolumn{7}{@{}l}{\emph{Mip-NeRF 360, 0.82~dB}} \\
bicycle & 9.33 & 0.360 & 0.910 & 0.435 & 0.960 & 0.523 \\
bonsai & 21.72 & 0.456 & 1.070 & 0.457 & 1.115 & 0.670 \\
counter & 17.13 & 0.330 & 0.945 & 0.361 & 1.019 & 0.544 \\
flowers & 3.75 & 0.511 & 0.983 & 0.524 & 1.101 & 0.661 \\
garden & 16.55 & 0.518 & 0.917 & 0.566 & 1.096 & 0.629 \\
kitchen & 25.78 & 0.424 & 0.969 & 0.472 & 1.030 & 0.555 \\
room & 15.57 & 0.326 & 0.956 & 0.352 & 1.016 & 0.545 \\
stump & 8.49 & 0.411 & 0.885 & 0.463 & 0.943 & 0.592 \\
treehill & 4.78 & 0.189 & 0.504 & 0.296 & 0.622 & 0.289 \\
\midrule
\multicolumn{7}{@{}l}{\emph{Tanks and Temples, 0.38~dB}} \\
train & 22.50 & 0.347 & 1.177 & 0.374 & 1.200 & 0.532 \\
truck & 13.52 & 0.488 & 0.977 & 0.505 & 0.983 & 0.681 \\
\midrule
\multicolumn{7}{@{}l}{\emph{Deep Blending, 0.12~dB}} \\
drjohnson & 32.07 & 0.638 & 0.963 & 0.685 & 0.986 & 0.819 \\
playroom & 35.44 & 0.485 & 0.865 & 0.525 & 0.885 & 0.738 \\
\midrule
mean & 17.43 & 0.422 & 0.932 & 0.463 & 0.997 & 0.598 \\
\bottomrule
\end{tabular}
\end{table*}

\subsubsection{Transforms at equal rendered quality}
Table~\ref{tab:transforms} compares the transforms by their appearance bytes at the target drop. The reference is plain quantization, which uses no transform. All methods share the geometry, the opacity, and one block Huffman coder in this comparison. The only exception is that GraphFT stores an SH degree in a simpler lossless form where this is smaller, which changes its ratios by less than 0.001 (Appendix~\ref{app:timing}). Relative to plain quantization, RAHT needs 0.189--0.638 of the bytes (mean 0.422), GraphFT needs 0.296--0.685 (mean 0.463), and the DCT needs 0.289--0.819 (mean 0.598). Figure~\ref{fig:appearance-curves} shows the curves of four scenes.

\begin{figure}[t]
\centering
\includegraphics[width=\columnwidth]{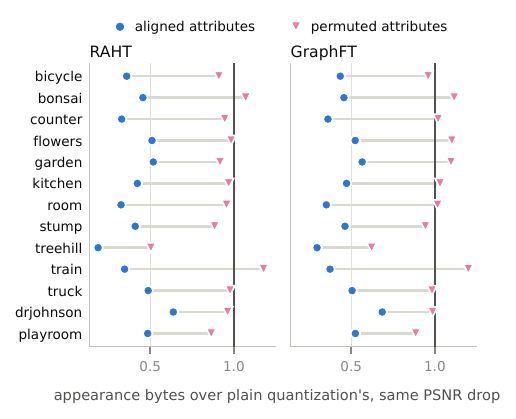}
\caption{Permuting the triangle attributes removes most of the appearance saving over plain quantization on 12 of 13 scenes. The axis is the appearance bytes at the target PSNR drop, over those of plain quantization (line at 1). The exception is \textit{treehill}, whose target is reached only at coarse steps, where appearance is a small part of the file.}
\label{fig:support-control}
\Description{Two dot plots, for RAHT and GraphFT, with one row per scene. With aligned attributes the ratios lie between 0.19 and 0.69. With permuted attributes they lie between 0.86 and 1.20 on every scene except treehill, where they are 0.50 and 0.62.}
\end{figure}

\subsubsection{The role of spatial alignment}
\label{sec:support-control}
The control breaks the alignment between the attributes and the geometry, and it keeps the transform, the quantizer, and the entropy coder. Before the transform, one random permutation per scene moves the SH coefficients and $\sigma$ of each triangle together to another triangle. After decoding, each value is put back on its own triangle, and the model is rendered. The bytes of the permutation are not charged, which favors the control.

Let $A$ and $S$ be the appearance bytes at the target drop with aligned and with permuted attributes, and let $P$ be those of plain quantization. The share of the saving that is lost is
\begin{equation}
\label{eq:loss}
L=\frac{S-A}{P-A},
\end{equation}
where $L=100\%$ means that the permuted version needs as many bytes as plain quantization. For example, on \textit{train} RAHT needs 0.347 of the bytes of plain quantization with aligned attributes and 1.177 with permuted ones, so $L=(1.177-0.347)/(1-0.347)=127\%$.

The prespecified criterion was $L>50\%$ on at least 12 of the 13 scenes, and both transforms meet it on exactly 12 (Figure~\ref{fig:support-control}). On these scenes, $L$ is 74--127\% for RAHT and 76--132\% for GraphFT. Four further permutations for RAHT, run post hoc at the two steps around the target, give 71.7--128.4\% on the same 12 scenes (Table~\ref{tab:permutations}). On \textit{treehill}, $L$ is 39\% for RAHT and 46\% for GraphFT. The target of this scene is reached only at coarse steps, where appearance takes only 2.7\% of the file. At a drop of 0.3~dB, RAHT loses 67\% of its saving on this scene as well (post hoc).

The two versions of RAHT were also compared at the same step, which needs no target (post hoc). The aligned version needs fewer bytes in all 84 pairs of files (0.36--0.89 of the bytes), its SSIM is higher in all of them, and its LPIPS is at most 0.0003 worse. At equal PSNR, the aligned version needs fewer bytes over the whole shared range of drops on 12 scenes. On \textit{flowers}, the permuted version needs fewer bytes at drops between 0.14 and 0.22~dB.

\begin{table*}[t]
\centering
\caption{The octree of the centroids against the two simpler trees. The saving and the files are read at each dataset's target drop: the share of the appearance saving that the tree keeps, with the block Huffman coder, and the complete file over that of the codec. The times are medians of three repeats at the fixed step of 0.15, for the decoder's tree and for the complete decoding.}
\label{tab:supports}
\small
\setlength{\tabcolsep}{3.6pt}
\begin{tabular}{@{}lrrrrrrrrrrrr@{}}
\toprule
 & \multicolumn{2}{c}{saving kept (\%)} & \multicolumn{2}{c}{file\,/\,codec} & \multicolumn{4}{c}{tree (s)} & \multicolumn{4}{c}{decoding (s)} \\ \cmidrule(lr){2-3} \cmidrule(lr){4-5} \cmidrule(lr){6-9} \cmidrule(lr){10-13}
scene & anchor & pair & anchor & pair & centroid & anchor & pair & evaluated & centroid & anchor & pair & evaluated \\
\midrule
\multicolumn{13}{@{}l}{\emph{Mip-NeRF 360, 0.82~dB}} \\
bicycle & 98 & 96 & 1.003 & 1.005 & 1.7 & 1.0 & 0.2 & 8.5 & 25.2 & 24.3 & 24.3 & 31.7 \\
bonsai & 91 & 86 & 1.026 & 1.043 & 1.4 & 0.8 & 0.2 & 6.9 & 20.1 & 19.4 & 19.4 & 25.4 \\
counter & 92 & 88 & 1.022 & 1.034 & 1.6 & 0.9 & 0.2 & 7.7 & 22.8 & 22.1 & 21.7 & 28.6 \\
flowers & 96 & 94 & 1.002 & 1.002 & 1.8 & 1.0 & 0.2 & 8.5 & 37.9 & 37.0 & 36.8 & 44.1 \\
garden & 96 & 92 & 1.007 & 1.012 & 1.8 & 1.0 & 0.2 & 8.7 & 36.3 & 35.4 & 35.1 & 43.1 \\
kitchen & 94 & 91 & 1.026 & 1.036 & 1.5 & 0.8 & 0.2 & 7.4 & 22.0 & 21.3 & 21.2 & 27.8 \\
room & 95 & 91 & 1.022 & 1.037 & 1.5 & 0.8 & 0.2 & 7.2 & 21.8 & 21.1 & 20.7 & 27.3 \\
stump & 95 & 93 & 1.006 & 1.008 & 1.7 & 0.9 & 0.2 & 8.4 & 25.0 & 24.1 & 24.3 & 31.5 \\
treehill & 100 & 98 & 1.000 & 1.002 & 1.7 & 1.0 & 0.2 & 8.5 & 36.1 & 35.6 & 35.7 & 42.7 \\
\midrule
\multicolumn{13}{@{}l}{\emph{Tanks and Temples, 0.38~dB}} \\
train & 97 & 93 & 1.014 & 1.030 & 1.5 & 0.8 & 0.2 & 7.2 & 32.4 & 31.8 & 31.7 & 37.9 \\
truck & 93 & 88 & 1.018 & 1.031 & 1.2 & 0.6 & 0.1 & 5.6 & 17.3 & 16.6 & 16.6 & 21.5 \\
\midrule
\multicolumn{13}{@{}l}{\emph{Deep Blending, 0.12~dB}} \\
drjohnson & 91 & 87 & 1.022 & 1.031 & 1.6 & 0.8 & 0.2 & 7.8 & 23.5 & 23.0 & 22.2 & 29.8 \\
playroom & 104 & 101 & 0.983 & 0.998 & 1.6 & 0.8 & 0.2 & 8.3 & 24.0 & 22.9 & 22.6 & 30.5 \\
\midrule
mean & 96 & 92 & 1.012 & 1.021 & 1.6 & 0.8 & 0.2 & 7.7 & 26.5 & 25.7 & 25.6 & 32.5 \\
\bottomrule
\end{tabular}
\par\smallskip
\footnotesize \emph{Centroid}, \emph{anchor}, and \emph{pair}: the trees, built by one leaner routine that uses the integers and the order that the decoder already has. \emph{Evaluated}: the octree of the centroids with the code as evaluated, measured in the same interleaved run on the same node. Table~\ref{tab:timing} is a separate run, so ratios of times are taken only within one table.
\end{table*}

\subsubsection{Simpler trees}
\label{sec:tree-results}
The anchor octree and the pair tree (Section~\ref{sec:simpler-trees}) replace the octree of the centroids, while the merge rule, the steps, and the entropy coder stay the same. If a tree needs $V$ appearance bytes at the target drop, it keeps $(P-V)/(P-A)$ of the saving. On average, the anchor octree keeps 96\% of the saving, and the pair tree keeps 92\% (Table~\ref{tab:supports}). The complete files are 1.2\% and 2.1\% larger on average, and \textit{playroom} is the only scene where they are smaller than those of the codec. Hence, the Morton order of the triangles already gives most of the saving, and the octree of the centroids adds a small part.

The decoder builds the octree of the centroids in 1.2--1.8~s and the pair tree in 0.1--0.2~s. However, the complete decoding with the pair tree still takes 0.94--0.99 of the time (mean 0.96). The prespecified threshold for a faster option was 0.9 on at least 11 scenes, and no scene reaches it. The codec therefore keeps the octree of the centroids, which gives the smaller files.

\subsubsection{Selection of RAHT}
\label{sec:raht-graphft}
RAHT and GraphFT both use the decoded geometry, and one of them had to be selected. The prespecified rule selects RAHT if its files are at most 1.02 times as large as those of GraphFT on at least 11 scenes, and if its decoding takes at most 0.7 of the time on every scene. With the entropy coder of each system, the RAHT file is 0.940--0.995 of the GraphFT file (mean 0.968). Its decoding takes 0.118--0.193 of the time (mean 0.151), because it needs no patches and no eigendecompositions (Table~\ref{tab:timing}). Therefore, the proposed codec uses RAHT. The two systems also differ in their step functions and entropy coders, so this result applies to these two configurations.

\begin{figure*}[t]
\centering
\includegraphics[width=\textwidth]{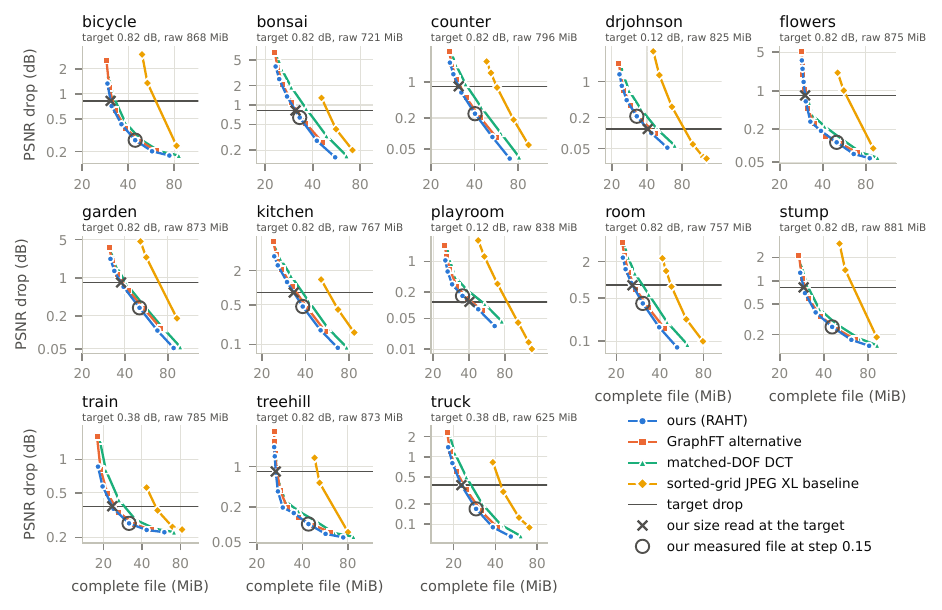}
\caption{Complete-file rate--distortion on all 13 scenes. The proposed codec has the smallest file at the target drop on every scene. Both axes are logarithmic, and every point has 16-bit geometry. The cross is our interpolated size at the target, and the circle is our measured file at the step of 0.15.}
\label{fig:rd-curves}
\Description{Thirteen panels plotting PSNR drop against complete file size for our codec, the GraphFT alternative, the DCT control and the sorted-grid JPEG XL baseline. Our codec has the smallest files at each scene's target.}
\end{figure*}

\subsection{Complete Files}
\label{sec:external}
\subsubsection{Baselines}
The main baseline is called the sorted-grid JPEG~XL baseline in this paper, and it applies the image-based strategy of GSICO \cite{martin2026gsico} to triangles. The triangles are placed in a square grid by the sorting method of Morgenstern et al.\ \cite{morgenstern2024gaussiangrids}, so that similar triangles are close to each other. The vertices are quantized on our 16-bit grid and stored as nine lossless JPEG~XL images \cite{alakuijala2019jpegxl}. The SH coefficients and $\sigma$ are stored as lossy JPEG~XL images in our color frame, and the opacity has 8 bits. The sort runs to convergence, and the vertex images use our vertex sort, which both favor the baseline.

The second baseline is a direct coder in the file format of GoDe, which we implemented from its released code. It sorts the triangles by the Morton code of their centroids, stores the vertices and $\sigma$ as 16-bit floats and the SH coefficients and the opacity as 8-bit integers, and compresses each array with Zstandard and a trained dictionary. It does not remove or fine-tune triangles.

Both baselines are our own implementations. The first one does not evaluate GSICO on Gaussians, and GoDe itself is evaluated in Section~\ref{sec:gode}.

\begin{table}[t]
\centering
\caption{Compression ratio ($\times$) of the complete file at each dataset's target PSNR drop, and our bytes over those of the sorted-grid JPEG~XL baseline. Every codec uses 16-bit geometry; ours, GraphFT, and the DCT share one geometry stream.}
\label{tab:ratios}
\small
\setlength{\tabcolsep}{3.4pt}
\begin{tabular}{@{}lrrrrr@{}}
\toprule
scene & ours & GraphFT & DCT & baseline & ours\,/\,baseline \\
\midrule
\multicolumn{6}{@{}l}{\emph{Mip-NeRF 360, 0.82~dB}} \\
bicycle & 28.26 & 27.37 & 26.30 & 14.32 & 0.507 \\
bonsai & 23.16 & 22.64 & 19.43 & 14.55 & 0.628 \\
counter & 25.64 & 24.97 & 22.41 & 14.04 & 0.548 \\
flowers & 29.05 & 28.89 & 28.24 & 14.97 & 0.515 \\
garden & 23.27 & 22.55 & 21.64 & 12.59 & 0.541 \\
kitchen & 23.09 & 22.13 & 20.07 & 13.30 & 0.576 \\
room & 29.31 & 28.53 & 24.93 & 15.89 & 0.542 \\
stump & 30.24 & 29.55 & 28.14 & 13.84 & 0.458 \\
treehill & 32.75 & 32.09 & 31.86 & 17.37 & 0.530 \\
\midrule
\multicolumn{6}{@{}l}{\emph{Tanks and Temples, 0.38~dB}} \\
train & 33.50 & 31.80 & 27.01 & 15.37 & 0.459 \\
truck & 27.46 & 26.40 & 23.39 & 14.26 & 0.519 \\
\midrule
\multicolumn{6}{@{}l}{\emph{Deep Blending, 0.12~dB}} \\
drjohnson & 20.33 & 19.12 & 16.94 & 9.88 & 0.486 \\
playroom & 20.78 & 19.91 & 16.36 & 10.07 & 0.485 \\
\midrule
mean & 26.68 & 25.84 & 23.59 & 13.88 & 0.523 \\
\bottomrule
\end{tabular}
\par\smallskip
\footnotesize Interpolated between the two measured files that bracket the target, with the logarithm of the bytes linear in the logarithm of the drop.
\end{table}

\begin{figure}[t]
\centering
\includegraphics[width=\columnwidth]{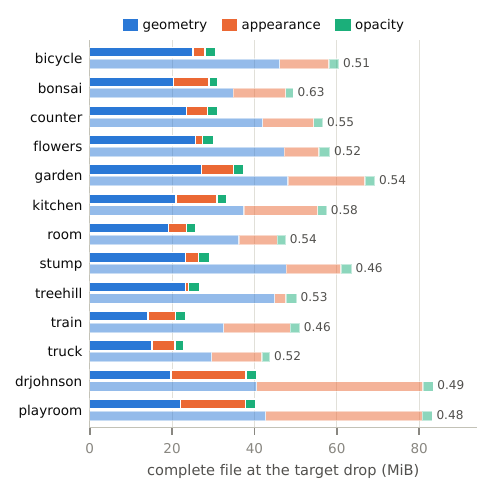}
\caption{Complete files at the target drops, by component. The upper bar of each scene is the proposed codec, and the lower, lighter bar is the sorted-grid JPEG~XL baseline. The number is our size over that of the baseline.}
\label{fig:components}
\Description{Two stacked bars per scene. Our geometry and our appearance are both smaller than those of the baseline on every scene, and the ratio of the totals lies between 0.46 and 0.63.}
\end{figure}

\subsubsection{Files at matched quality}
At the target drops, the files of the proposed codec are $20.33$--$33.50\times$ smaller than the trained models, with a mean of $26.68\times$ (Table~\ref{tab:ratios}, Figure~\ref{fig:rd-curves}). The main baseline reaches $9.88$--$17.37\times$, so the proposed codec needs 0.458--0.628 of its bytes, with a mean of 0.523, which is 47.7\% less. Compared with the files that use GraphFT and the DCT, it needs 3.2\% and 11.9\% fewer bytes on average.

The comparison with the main baseline does not depend on the choice of the targets. At a common drop of 0.38~dB, which both codecs reach on all 13 scenes, our files are 48.2\% smaller on average. Over the shared range of the two interpolated curves, the smallest saving on any scene is 30.9\% (Appendix~\ref{app:targets}). The measured files show the same result without interpolation (post hoc). For 47 of the 51 baseline files, a smaller file of our codec has at least the same PSNR, and the other four have a higher PSNR than our finest file. The result also holds for the other metrics. At the SSIM and the LPIPS that the baseline has at the target drop, the proposed codec needs 0.344--0.634 and 0.445--0.646 of its bytes. At the same PSNR drop, the LPIPS of our files is worse on 9 of 13 scenes, by at most 0.014.

The direct coder has no quality setting. Its files are $5.25$--$6.31\times$ smaller than the trained models (mean $5.69\times$), at a PSNR drop of only 0.005--0.053~dB. With finer steps, our codec reaches this quality on \textit{counter} and \textit{garden}, where it needs 0.624 and 0.769 of the bytes. To find what limits the other 11 scenes, we quantized one part at a time and kept all other values of the trained model. On 10 of the 11 scenes, the 16-bit vertex grid alone already has a larger drop than the direct coder. The 8-bit opacity alone has a larger drop on no scene, and it changes PSNR by at most 0.003~dB. Hence, the vertex grid limits the quality of the proposed codec on these scenes, and the direct coder is the better choice for nearly lossless files.

\subsubsection{Source of the difference}
Figure~\ref{fig:components} separates our files and those of the main baseline by component (Table~\ref{tab:parts}). Our geometry needs 0.435--0.583 of the geometry bytes of the baseline (mean 0.526), and our appearance needs 0.198--0.685 of its appearance bytes (mean 0.400). The geometry gives 48--92\% of the difference between the complete files (mean 70\%). The appearance coder contributes as well. If the geometry images of the baseline are replaced by our geometry segment, the sum of the parts is still larger than our file on every scene, and our file needs 0.644--0.932 of these bytes (mean 0.783, Appendix~\ref{app:targets}).

\subsubsection{One fixed setting}
\begin{table*}[t]
\centering
\caption{One fixed setting on all 13 scenes: 16-bit geometry and a step of 0.15. Every value is measured on a complete file, without interpolation. Geometry takes 45--63\% of the file.}
\label{tab:operating-point}
\small
\setlength{\tabcolsep}{4pt}
\begin{tabular}{@{}lrrrrrrrrrr@{}}
\toprule
 & \multicolumn{4}{c}{MiB} & ratio & PSNR drop & \multicolumn{2}{c}{SSIM} & \multicolumn{2}{c}{LPIPS} \\ \cmidrule(lr){2-5} \cmidrule(lr){8-9} \cmidrule(lr){10-11}
scene & geometry & appearance & opacity & total & $\times$ & dB & value & change & value & change \\
\midrule
\multicolumn{11}{@{}l}{\emph{Mip-NeRF 360, 0.82~dB}} \\
bicycle & 25.15 & 16.64 & 2.68 & 44.47 & 19.52 & 0.275 & 0.724 & $-0.014$ & 0.243 & $+0.019$ \\
bonsai & 20.33 & 10.64 & 2.09 & 33.07 & 21.79 & 0.640 & 0.940 & $-0.009$ & 0.164 & $+0.022$ \\
counter & 23.57 & 14.25 & 2.42 & 40.25 & 19.77 & 0.242 & 0.903 & $-0.010$ & 0.174 & $+0.017$ \\
flowers & 25.67 & 21.60 & 2.76 & 50.04 & 17.48 & 0.115 & 0.575 & $-0.009$ & 0.328 & $+0.012$ \\
garden & 27.15 & 20.87 & 2.63 & 50.65 & 17.24 & 0.281 & 0.838 & $-0.011$ & 0.140 & $+0.018$ \\
kitchen & 20.95 & 15.02 & 2.32 & 38.28 & 20.03 & 0.465 & 0.919 & $-0.011$ & 0.126 & $+0.015$ \\
room & 19.17 & 9.01 & 2.26 & 30.44 & 24.88 & 0.413 & 0.918 & $-0.012$ & 0.187 & $+0.025$ \\
stump & 23.31 & 19.53 & 2.74 & 45.59 & 19.32 & 0.252 & 0.728 & $-0.015$ & 0.262 & $+0.018$ \\
treehill & 23.22 & 18.01 & 2.72 & 43.94 & 19.87 & 0.103 & 0.580 & $-0.014$ & 0.342 & $+0.022$ \\
\midrule
\multicolumn{11}{@{}l}{\emph{Tanks and Temples, 0.38~dB}} \\
train & 14.17 & 14.97 & 2.55 & 31.70 & 24.76 & 0.267 & 0.793 & $-0.028$ & 0.227 & $+0.045$ \\
truck & 15.12 & 11.81 & 2.09 & 29.02 & 21.54 & 0.169 & 0.879 & $-0.010$ & 0.124 & $+0.019$ \\
\midrule
\multicolumn{11}{@{}l}{\emph{Deep Blending, 0.12~dB}} \\
drjohnson & 19.76 & 10.30 & 2.65 & 32.72 & 25.21 & 0.212 & 0.886 & $-0.004$ & 0.266 & $+0.016$ \\
playroom & 22.09 & 10.72 & 2.50 & 35.31 & 23.74 & 0.163 & 0.884 & $-0.006$ & 0.256 & $+0.022$ \\
\midrule
mean & 21.51 & 14.87 & 2.49 & 38.88 & 21.17 & 0.277 & 0.813 & $-0.012$ & 0.218 & $+0.021$ \\
\bottomrule
\end{tabular}
\par\smallskip
\footnotesize Appearance is the SH color and $\sigma$. The total includes a header of about 5.6~KiB. The drop and the changes are relative to the uncompressed model, and all metrics are averaged over the test views.
\end{table*}

Table~\ref{tab:operating-point} reports the measured files with a step of 0.15 on every scene. They are $17.24$--$25.21\times$ smaller than the trained models, with a mean of $21.17\times$. The PSNR drop is 0.10--0.64~dB, with a mean of 0.28~dB. On average, SSIM falls by 0.012 and LPIPS rises by 0.021. The drop is below the target of the dataset on 11 of the 13 scenes, and it is above the target by 0.092~dB on \textit{drjohnson} and by 0.043~dB on \textit{playroom}.

When the SH coefficients and $\sigma$ keep their original values, and only the geometry and the opacity are coded, the drop is 0.008--0.219~dB (mean 0.074). This is 5--82\% of the drop at the fixed step, and it is more than half on \textit{train} (82\%), \textit{bicycle} (63\%), \textit{treehill} (53\%), and \textit{stump} (52\%). Almost all of it comes from the vertex grid. The mean drop is 0.073~dB with the vertex grid alone and 0.001~dB with the opacity alone.

\begin{table*}[t]
\centering
\caption{GoDe on the same trained models. In contrast to our codec, GoDe uses the training images, removes triangles, and is progressive: one file holds all levels up to the given quality. For each scene, GoDe has the best of the tested settings (Table~\ref{tab:gode-settings}). \emph{Not reached}: no level of any setting is within the target drop. A higher SSIM and a lower LPIPS are better.}
\label{tab:gode}
\small
\setlength{\tabcolsep}{4.5pt}
\begin{tabular}{@{}lrrrrrrrrr@{}}
\toprule
 & GoDe's & \multicolumn{4}{c}{size at the target drop (MiB)} & \multicolumn{4}{c}{at the size of level 4} \\ \cmidrule(lr){3-6} \cmidrule(lr){7-10}
scene & smallest drop & ours & GoDe & one level & ours\,/\,GoDe & MiB & PSNR (dB) & SSIM & LPIPS \\
\midrule
\multicolumn{10}{@{}l}{\emph{Mip-NeRF 360, 0.82~dB}} \\
bicycle & $1.02$ & 30.72 & \multicolumn{2}{c}{not reached} & -- & 40.3 & $+1.18$ & $+0.088$ & $-0.104$ \\
bonsai & $1.25$ & 31.11 & \multicolumn{2}{c}{not reached} & -- & 33.6 & $+1.00$ & $+0.010$ & $-0.018$ \\
counter & $0.66$ & 31.05 & 43.74 & 42.45 & 0.710 & 36.7 & $+0.51$ & $+0.013$ & $-0.027$ \\
flowers & $0.25$ & 30.11 & 26.78 & 26.14 & 1.124 & 39.9 & $+0.45$ & $+0.074$ & $-0.082$ \\
garden & $1.04$ & 37.53 & \multicolumn{2}{c}{not reached} & -- & 38.9 & $+0.84$ & $+0.062$ & $-0.090$ \\
kitchen & $1.32$ & 33.20 & \multicolumn{2}{c}{not reached} & -- & 33.8 & $+0.79$ & $+0.019$ & $-0.038$ \\
room & $-0.07$ & 25.84 & 13.21 & 13.03 & 1.956 & 32.2 & $-0.23$ & $+0.005$ & $-0.022$ \\
stump & $0.62$ & 29.12 & 56.08 & 54.42 & 0.519 & 41.9 & $+0.73$ & $+0.055$ & $-0.075$ \\
treehill & $-0.31$ & 26.66 & 10.68 & 10.65 & 2.496 & 40.6 & $-0.28$ & $+0.031$ & $-0.086$ \\
\midrule
\multicolumn{10}{@{}l}{\emph{Tanks and Temples, 0.38~dB}} \\
train & $0.14$ & 23.43 & 32.58 & 31.74 & 0.719 & 24.0 & $+0.15$ & $+0.032$ & $-0.047$ \\
truck & $0.24$ & 22.76 & 34.87 & 34.02 & 0.653 & 21.9 & $+0.16$ & $+0.020$ & $-0.043$ \\
\midrule
\multicolumn{10}{@{}l}{\emph{Deep Blending, 0.12~dB}} \\
drjohnson & $0.22$ & 40.59 & \multicolumn{2}{c}{not reached} & -- & 27.0 & $+0.08$ & $+0.009$ & $-0.030$ \\
playroom & $-0.33$ & 40.35 & 20.54 & 20.05 & 1.965 & 28.6 & $-0.41$ & $-0.009$ & $-0.005$ \\
\midrule
mean &  & 30.96 &  &  &  & 33.8 & $+0.38$ & $+0.031$ & $-0.051$ \\
mean, 8 reached &  & 28.66 &  &  &  & 33.2 & $+0.13$ & $+0.027$ & $-0.049$ \\
mean, 5 not reached &  & 34.63 &  &  &  & 34.7 & $+0.78$ & $+0.038$ & $-0.056$ \\
\bottomrule
\end{tabular}
\par\smallskip
\footnotesize \emph{One level}: the same triangles written by GoDe's encoder without the split into levels. The ratio uses the progressive file. At the size of level 4 of GoDe, the table lists our value minus that of GoDe, where ours is interpolated between two measured files, linearly in the logarithm of the size. The last two rows split the mean by the scenes on which GoDe reaches the target. The smallest drop is negative where GoDe is better than the uncompressed model.
\end{table*}

\begin{figure*}[t]
\centering
\includegraphics[width=\textwidth]{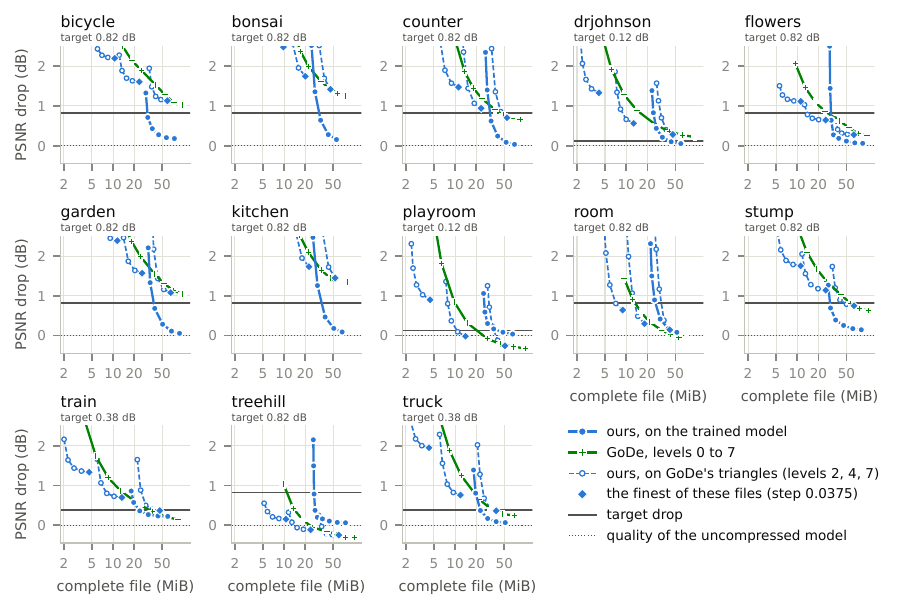}
\caption{Our codec and GoDe on the same trained models. The green curve is the progressive file of GoDe with the setting that is bold in Table~\ref{tab:gode-settings}. The dashed curves are our codec on the triangles of three GoDe levels from the first run of each scene, and a diamond marks the file in Table~\ref{tab:gode-hybrids}. Points with a drop above 2.5~dB are not shown, which includes the diamond of \textit{kitchen} at level~2. Below the dotted line, a model has a higher PSNR than the uncompressed one.}
\label{fig:gode-curves}
\Description{Thirteen panels plotting PSNR drop against complete file size. GoDe covers 4 to 103 MiB and our codec 18 to 88 MiB. At the sizes of levels 4 and 5 of GoDe, our curve is lower on ten scenes, and the curve of GoDe is lower on playroom, room, and treehill. The dashed curves of levels 2 and 4 reach below the curve of GoDe on every scene.}
\end{figure*}

\subsubsection{Comparison with GoDe}
\label{sec:gode}
GoDe \cite{disario2026gode} uses the training images, which the proposed codec does not need. It removes triangles, fine-tunes the remaining ones for 30{,}000 steps, and writes a progressive file with several levels of quality. We ran the released code without changes on the same 13 trained models, with eight levels per scene, and scored every decoded level in the same way as our files. For each scene, we report the best of up to three settings, i.e., the one with the smallest file at the target, or the one with the smallest drop if none reaches the target. In a separate check on two scenes, its complete recipe agrees with the published results at the four finer levels, while the four coarser levels have a lower PSNR and smaller files (Appendix~\ref{app:gode}).

The prespecified criterion for a general advantage was a smaller file on at least 11 of the 13 scenes, and neither method meets it (Table~\ref{tab:gode}, Figure~\ref{fig:gode-curves}). Our files are smaller on \textit{counter}, \textit{stump}, \textit{train}, and \textit{truck}, where they need 0.519--0.719 of the bytes of GoDe. The files of GoDe are smaller on four other scenes. Our files need 1.12 times its bytes on \textit{flowers}, and 1.96--2.50 times on \textit{playroom}, \textit{room}, and \textit{treehill}. On the remaining 5 scenes, GoDe does not reach the target with any setting. If our files have to match or exceed the quality of GoDe at the target in SSIM or in LPIPS instead, the same method is smaller on each of the 8 scenes.

The result follows from the number of triangles that GoDe can remove. At the target, it keeps about 8--23\% of the triangles on the four scenes where its files are smaller, and about 34--49\% on the four scenes where ours are smaller. Our files need only 7--11 bytes per triangle, compared with 28--36 bytes for GoDe, but they store every triangle. On \textit{bicycle}, \textit{bonsai}, \textit{garden}, and \textit{kitchen}, the smallest drop of GoDe is 1.02--1.32~dB, although its finest level lacks at most 66 triangles of a scene. The quantization of GoDe changes PSNR by at most 0.051~dB at levels 2, 4, and 7 of the first run of each scene, so most of this loss comes from the fine-tuning.

We also compared the two methods at equal file size (post hoc). At the size of level~4 of GoDe on each scene, which is 21.9--41.9~MiB, our PSNR is higher on 10 of 13 scenes, our SSIM on 12, and our LPIPS is better on all 13. The mean PSNR difference is 0.38~dB. It is 0.78~dB on the 5 scenes on which GoDe does not reach the target, and 0.13~dB on the other 8. However, GoDe reaches much smaller sizes. Its coarsest level takes 3.8--10.2~MiB, while the smallest files of our codec take 18.1--31.6~MiB on the original, unpruned models.

The two methods can also be combined. Our codec was applied to the triangles of levels 2, 4, and 7 of GoDe, i.e., after GoDe had removed and fine-tuned them and before it quantizes them (Table~\ref{tab:gode-hybrids}). For the same triangles, our files do not reach the quality of the GoDe file that holds this one level in any of the 39 cases. At a step of 0.0375, they take 0.446--0.703 of its bytes, and their drop is 0.016--0.229~dB larger. In 30 of the 39 cases, the vertex grid alone already has a larger drop than the GoDe file, so a finer appearance step is not expected to be sufficient. A second comparison (post hoc) allows GoDe a different number of triangles and reads its size at the drop of our file. At levels 2 and 4, our files need 0.456--0.807 of the bytes of its progressive files (mean 0.634), and they are smaller in all 26 cases. The ratio rises from level 2 to level 4 and from level 4 to level 7 on every scene, with means of 0.587, 0.680, and 0.995. At level~7, where almost no triangle is removed, our files are smaller on 8 of 13 scenes. Hence, the combination saves bytes on reduced models, at a lower quality than the fine-tuned model has.

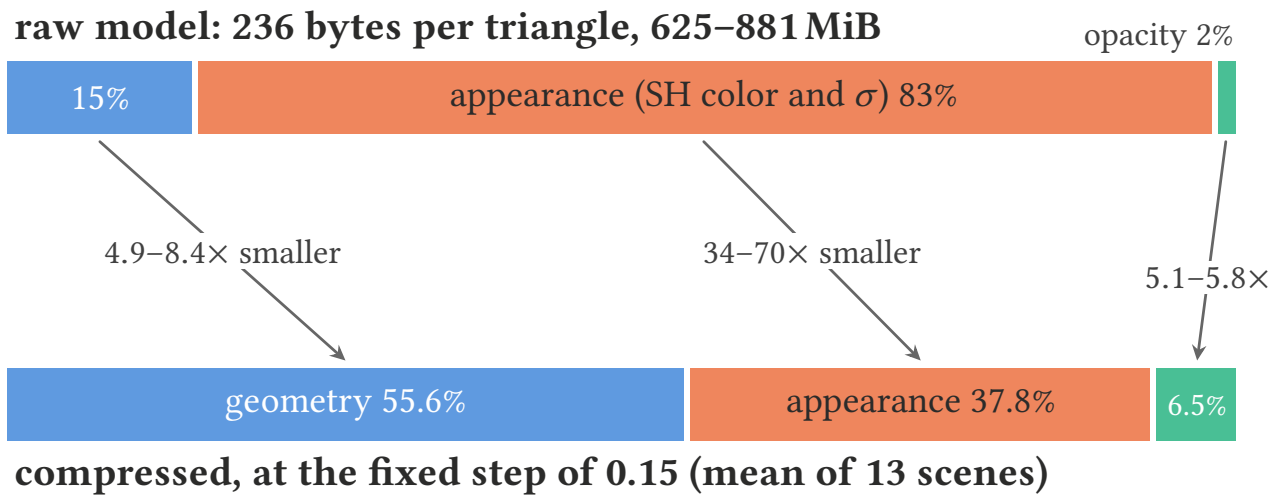
\begin{figure}[t]
\centering
\resizebox{\columnwidth}{!}{
\begin{tikzpicture}[dia, x=1.3cm, y=1cm]
\node[head, anchor=south west] at (0,0.5) {raw model: 236 bytes per triangle, 625--881\,MiB};
\fill[geomc!75] (0,0) rectangle (0.900,0.46); \fill[appc!80] (0.930,0) rectangle (5.883,0.46); \fill[opac!80] (5.913,0) rectangle (6.0,0.46);
\fill[geomc!75] (0,-1.95) rectangle (3.304,-1.49); \fill[appc!80] (3.334,-1.95) rectangle (5.581,-1.49); \fill[opac!80] (5.611,-1.95) rectangle (6.0,-1.49);
\node[text=white] at (0.45,0.23) {15\%}; \node at (3.4,0.23) {appearance (SH color and $\sigma$) 83\%}; \node[lab, anchor=south east] at (6.02,0.47) {opacity 2\%};
\node[text=white] at (1.65,-1.72) {geometry 55.6\%}; \node at (4.46,-1.72) {appearance 37.8\%}; \node[text=white] at (5.81,-1.72) {\fontsize{6}{7}\selectfont 6.5\%};
\draw[flow] (0.45,-0.05) -- node[lab, fill=white] {$4.9$--$8.4\times$ smaller} (1.65,-1.44);
\draw[flow] (3.4,-0.05) -- node[lab, fill=white] {$34$--$70\times$ smaller} (4.46,-1.44);
\draw[flow] (5.95,-0.05) -- node[lab, fill=white, pos=0.62] {$5.1$--$5.8\times$} (5.81,-1.44);
\node[head, anchor=north west] at (0,-2.0) {compressed, at the fixed step of 0.15 (mean of 13 scenes)};
\end{tikzpicture}}
\caption{The byte budget before and after compression at the fixed step of 0.15. Geometry becomes the largest part on 12 of 13 scenes. Per scene, geometry takes 45--63\% of the compressed file, appearance 30--47\%, and opacity 5--8\%.}
\label{fig:budget}
\Description{Two bars. The raw model is 15 percent geometry, 83 percent appearance and 2 percent opacity. The compressed file is on average 56 percent geometry, 38 percent appearance and 6.5 percent opacity.}
\end{figure}

\subsection{Where the Bytes Go}
\label{sec:breakdown}
Appearance takes 83\% of a trained model and geometry takes 15\%, and the codec changes this order (Figure~\ref{fig:budget}). At the target drops, geometry takes 48.7--87.1\% of the compressed file (mean 70.4\%), and it is the largest part on all 13 scenes. The shares depend on the quality (Table~\ref{tab:component-shares}). At the step of 0.15, geometry is the largest part on 12 scenes. At a step of 0.0375, appearance is the largest part on all 13 scenes, with 59--72\% of the file. A better geometry coder would therefore help most at the target drops, and a better appearance coder at fine steps.

Three ways to store less data were also tested (Appendix~\ref{app:less-data}). Without retraining, the removal of 30\% of the triangles already costs more than the target drop on the four scenes that were rendered. Without the SH coefficients of degree 3, the codec reaches the target on only four scenes, where the files need 0.992--1.075 of the bytes. Vector quantization of the higher SH degrees needs more bytes than the transform in most cases.

\begin{figure*}[t]
\centering
\includegraphics[width=0.84\textwidth]{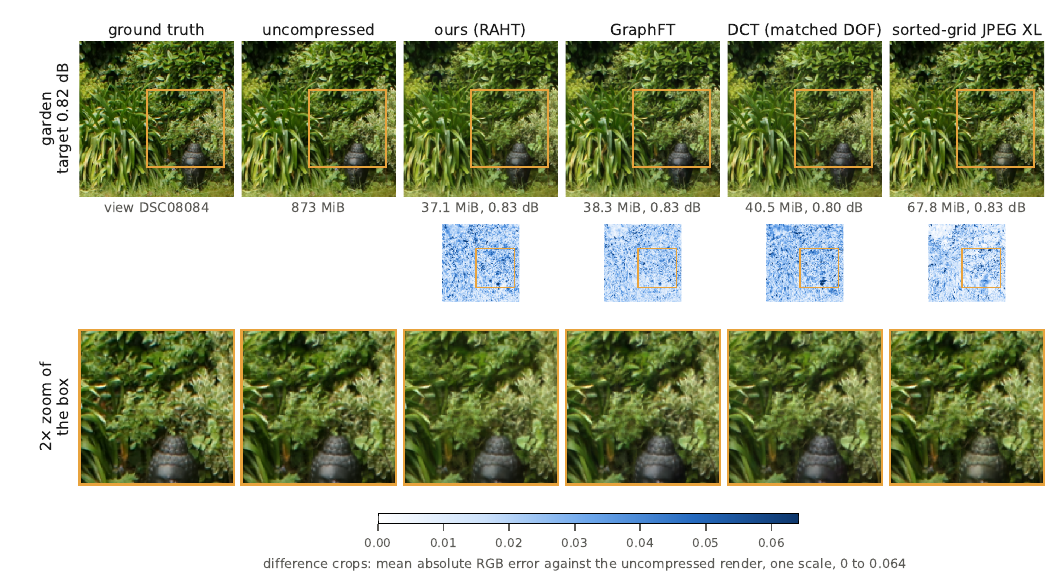}
\caption{\textit{Garden} at PSNR drops near the target of 0.82~dB for every codec. The error maps are computed against the render of the uncompressed model on one scale, and the last row is a $2\times$ zoom at the most visible error. The numbers are the size of the complete file and its PSNR drop over all test views.}
\label{fig:visual}
\Description{Six columns: ground truth, uncompressed, our codec, GraphFT, DCT and the sorted-grid JPEG XL baseline. Rows show a crop, its error map and a zoomed window.}
\end{figure*}

\subsection{Visual Quality}
\label{sec:visual}
Figure~\ref{fig:visual} shows a test view of \textit{garden} for four codecs at PSNR drops of 0.80--0.83~dB. The files were encoded for this figure (Appendix~\ref{app:targets}). The four images are similar, and the main difference is the file size. Our file takes 37.1~MiB, and the file of the main baseline takes 67.8~MiB. In the leaves of this crop, our file smooths more of the fine color detail than the baseline. Its mean absolute error against the uncompressed render is 0.023 in the crop, compared with 0.018 for the baseline. Over the complete view, the two values are 0.017 and 0.016. Figure~\ref{fig:crops} in the appendix shows the same comparison for \textit{truck}.

\subsection{Coding Cost}
\label{sec:runtime}
The coding times were measured at the fixed step of 0.15 with eight CPU threads (Table~\ref{tab:timing}). The codec is written in Python and is not optimized. Encoding takes 63.6--110.1~s per scene, and decoding takes 21.2--46.0~s. The geometry takes 42--49\% of the encoding time, and the search over the three sort axes alone takes 26--31\%. A leaner routine for the octree, which gives the same files and decoded models, reduces the decoding to 0.79--0.86 of the time (mean 0.81, Appendix~\ref{app:timing}).

The main baseline was timed in a separate run, together with our codec on the same node. It encodes a scene in 77--107~s after its sort, which takes another 12--20~minutes on an NVIDIA L40S GPU. It is faster to decode with 14.8--19.3~s. Our decoder takes 24.3--45.4~s in this run, which is 1.6--2.4 times as long. The peak memory of our codec is 5.7--7.4~GiB for encoding and 4.3--6.1~GiB for decoding.

GoDe needs a GPU and the training images to compress a model. By its own timer, the fine-tuning takes 26--44~minutes per scene on an NVIDIA L40S GPU. Its decoder is much faster than ours, since it takes at most 1.0~s for all levels of a scene on this GPU, including the time to read the files.

All 13 scenes were also encoded and decoded on Linux and on Windows with different versions of Python and NumPy. The size of the file and all decoded values are the same on the two systems (Appendix~\ref{app:protocol}).

\section{Discussion}
\label{sec:discussion}

\subsection{Spatial Alignment and the Choice of the Tree}
The decoded geometry defines each triangle’s neighborhood at no additional storage cost. Permuting the attributes removes at least 71\% of the appearance saving on 12 of 13 scenes, and a tree that is built only from the order of the triangles keeps 92\% of it on average. For the design of a codec, this means that a spatial order of the triangles already gives most of the saving, and a tree that reads the centroids is optional. The pair tree needs 0.465 of the bytes of plain quantization on average, while the DCT, which uses the same order, needs 0.598. The two differ in the basis, the layout of the values, and the order in which the coefficients are read, and we did not separate these effects.

The choice between the two geometry-based transforms has a small effect on the size and a large effect on the time. The files with RAHT are 0.5--6\% smaller than those with GraphFT at the target drops, and their decoding is 5.2--8.5 times faster at the fixed step. For a support that the decoder rebuilds, the decoding time should therefore be compared together with the file size.

\subsection{The Remaining Cost of the Geometry}
At the fixed step of 0.15, appearance is 34--70 times smaller than in the trained model, while geometry is only 4.9--8.4 times smaller. After the triangles are sorted, the anchor of a triangle takes 7--15 bits instead of 48. The two offsets, which hold the size, the shape, and the orientation of the triangle, take the other 74--78\% of the geometry bits. The previous triangle predicts them poorly, since the context from its offsets reduces their bytes by only 1.2--8.0\%. Smaller files at the target drops therefore require a better predictor for the offsets. A similar shift is reported for Gaussians. In an ablation of POTR on one scene, the position, scale, and rotation together take about 61\% of the compressed model after pruning \cite{ramlot2026potr}.

\subsection{When to Use the Codec}
The proposed codec and GoDe are suited to different cases. If only the trained model is available, for example in an archive, the proposed codec can be applied without images and without a GPU. If the training images are available, GoDe reaches much smaller sizes, gives several levels of quality in one file, and decodes faster. For nearly lossless files, a direct coder with 16-bit floats has a smaller PSNR drop on 11 of 13 scenes than the proposed codec at any tested step.

\subsection{Limitations and Future Work}
\label{sec:limitations}
\textit{Codec.} The 16-bit vertex grid limits the highest quality. Since every triangle is stored, the smallest files of the original, unpruned models take 18--32~MiB in our tests. Each file has one level of quality. One geometry depth and all SH degrees are used on every scene, although 15 bits gives a smaller file at the target drop on \textit{room} and \textit{treehill} (Appendix~\ref{app:sensitivity}), and \textit{flowers} and \textit{treehill} have smaller files at small drops without degree 3 (Appendix~\ref{app:less-data}). The decoded model has the same number of triangles as the trained one, so no faster rendering is expected.

\textit{Evaluation.} The JPEG~XL baseline and the direct coder are our own implementations. GoDe is the one published method that was run on our models, its settings were not tuned for them, and our check does not match its published results at the four coarser levels (Appendix~\ref{app:gode}). The sizes at the target drops are interpolated on curves that are measured on the test views. A user without images cannot select the step for a given drop, and the files at the fixed step show what the codec gives in this case. The permutation control does not reach the same result on \textit{treehill} at the target drop. The codec was tested only on models of the original Triangle Splatting.

\textit{Future work.} The first direction is the coding of the offsets. The centroid, the orientation, and the shape of a triangle could be stored separately with a different precision. In our tests on four scenes, this form needed 4--13\% fewer bits than the vertex grid at the same render error and the finest rate, when both were coded with Zstandard (Appendix~\ref{app:sensitivity}). The second direction is a finer grid for models with fewer triangles. On the reduced models of GoDe, our files are smaller at equal drop, but the 16-bit grid keeps them below the quality of the fine-tuned models (Section~\ref{sec:gode}). In addition, the codec will be extended to Triangle Splatting+ \cite{held2025trianglesplattingplus}.

\section{Conclusion}
\label{sec:conclusion}
This paper proposed a post-training codec for Triangle Splatting that needs only the trained model. The geometry is coded first, and the appearance is transformed on an octree that the encoder and the decoder build from the decoded triangles.

On 13 scenes with one fixed setting, the files are on average $21.2\times$ smaller than the trained models at a mean PSNR drop of 0.28~dB. At matched PSNR, the interpolated sizes are on average 47.7\% below those of a sorted-grid JPEG~XL baseline. The comparison with GoDe on the same models has no general winner. Our files are smaller at the target drops on 4 scenes, those of GoDe are smaller on 4, and GoDe does not reach the target on 5. GoDe is the better choice for very small or progressive files when the training images are available.

The saving of the transform comes mostly from the spatial order of the triangles. When the attributes are permuted between the triangles, at least 71\% of the appearance saving is lost on 12 of 13 scenes. A tree that only pairs the triangles in Morton order keeps 92\% of the saving on average, with complete files that are 2.1\% larger than those of the octree. After compression, geometry is the largest part of the file at the target drops on every scene, and most of its bits belong to the offsets. A better predictor for the offsets is the next step of this work.

\section*{Data and Code Availability}
The codec, the sorted-grid JPEG~XL baseline, the direct coder, and the scripts that run GoDe are available at \url{https://github.com/rezvanjoshaghani/triangle-splatting-codec} under the MIT License. The files of the released version decode to the same values as the files in the evaluation. At $\Delta=0.15$, they are 6.5--7.0~KiB smaller than the sizes in this paper, because the header and the description of the appearance segment are shorter in the released version. The trained models and the evaluation records are not released. The appendix describes the file format and the settings of the evaluation.

\section*{Acknowledgments}

We would like to acknowledge the high-performance computing support of the Borah compute cluster (DOI: \href{https://doi.org/10.18122/oit/3/boisestate}{10.18122/oit/3/boisestate}) provided by Boise State University's Research Computing Department.

This work also used the Delta CPU and GPU resources at the National Center for Supercomputing Applications (NCSA) through allocation CIS261148 from the Advanced Cyberinfrastructure Coordination Ecosystem: Services \& Support (ACCESS) program, which is supported by U.S. National Science Foundation grants \#2138259, \#2138286, \#2138307, \#2137603, and \#2138296~\cite{boerner2023access}.

\section*{Acknowledgment of AI Use}
The authors used Anthropic Claude and Claude Code to assist with manuscript preparation, language editing, figure preparation, code development, and experimental execution. The research questions, experimental design, analysis, interpretation of results, and scientific conclusions remain the responsibility of the authors. All AI-assisted materials were reviewed and revised by the authors.

\bibliographystyle{ACM-Reference-Format}
\bibliography{ref}

\appendix
\section{Protocol and Reproduction Details}
\label{app:protocol}

\subsection{Rendering and Metrics}
\label{app:metrics}
\paragraph{Rendering.} The test views are every eighth camera in the sorted order of the image names, which gives 378 views over the 13 scenes. Every scene is rendered on a black background, as in its training. The images of Mip-NeRF~360 are rendered at a width of 1600 pixels, which is the rule of the original implementation for larger images. The images of Tanks and Temples ($979\times546$ and $980\times545$) and Deep Blending ($1332\times876$ and $1264\times832$) keep their own size. Each render is stored as an 8-bit image before the metrics are computed. For the uncompressed models, each of our renders agrees with the render of the original implementation at 71.4~dB or more, and the average PSNR of a scene differs by at most 0.00005~dB.

\paragraph{Metrics.} The PSNR of a view is computed from the mean squared error over all pixels and the three color channels, and it is averaged over the views of a scene. This definition is used for all results on our 13 trained models. The separate check of GoDe in Table~\ref{tab:gode-check} uses the formula of GoDe, which computes one PSNR per color channel and averages the three values. SSIM and LPIPS are computed with the evaluation code of the original implementation (commit \texttt{d384545}), where SSIM uses a Gaussian window of 11 pixels and LPIPS uses the VGG network on images between 0 and 1. Averages, ratios, and thresholds are computed from unrounded values, so the last digit can differ from a value that is computed from the printed tables.

\subsection{Reading the Curves}
\label{app:targets}
\paragraph{Drops of zero or less.} The rule of Section~\ref{sec:reading} requires a positive drop, but some levels of GoDe have a higher PSNR than the uncompressed model. If the finer one of the two bracketing files has a drop of zero or less, the logarithm of the size is interpolated linearly in the drop. This rule is needed for the target on \textit{playroom} and for four rows of Table~\ref{tab:gode-hybrids} on \textit{playroom} and \textit{treehill}.

\paragraph{Equal SSIM and LPIPS\@.} We first read the SSIM or the LPIPS that the other method has at the target drop, and then the size at which the proposed codec has the same value. The first value is interpolated linearly in the logarithm of the drop for the JPEG~XL baseline. For GoDe, it is interpolated linearly in the drop, since its drop can be negative. The second step interpolates the logarithm of the size linearly in the metric. If several pairs of neighboring files bracket the value, the pair with the smallest files is used. On \textit{stump}, our smallest file is already better than GoDe at the target, so its size is an upper bound.

\paragraph{Sensitivity to the targets.} At the six common drops of 0.12, 0.2, 0.3, 0.38, 0.5, and 0.82~dB, the mean ratio of our files to the JPEG~XL baseline is 0.515--0.552. Each mean uses the scenes on which both curves reach the drop (7 scenes at 0.12~dB, 11 at 0.2~dB, 12 at 0.82~dB, and all 13 at the other three). On the 7 scenes that reach all six drops, the mean is 0.495--0.552. At 0.38~dB, the mean is 0.518. Over the shared range of the two interpolated curves, the largest ratio of a scene is 0.543--0.691, and the maximum is on \textit{bonsai} at 0.20~dB. The average of the logarithm of the size ratio over the logarithm of the drop is a variant of the Bj{\o}ntegaard metric \cite{bjontegaard2001bdrate}. After exponentiation, it gives a ratio of 0.467--0.648 with a mean of 0.532. A linear interpolation of the size in the drop gives a mean compression ratio of $26.37\times$ and a mean ratio to the baseline of 0.499. Among the 47 measured baseline files that have a smaller file of our codec with at least the same PSNR, the largest size ratio is 0.776.

\paragraph{Our geometry with the images of the baseline.} In Section~\ref{sec:external}, the geometry images of the baseline are replaced by our geometry segment, while its other images, mask, and header stay as they are. The result is a sum of measured parts. A decoder of such a file also needs to know which triangle belongs to each cell of the grid. The mean ratio of 0.783 charges nothing for this information. A uniformly random order of $N$ triangles costs $\log_2 N!$ bits, and with this cost the codec needs 0.563--0.729 of the bytes (mean 0.638).

\begin{figure*}[t]
\centering
\includegraphics[width=0.84\textwidth]{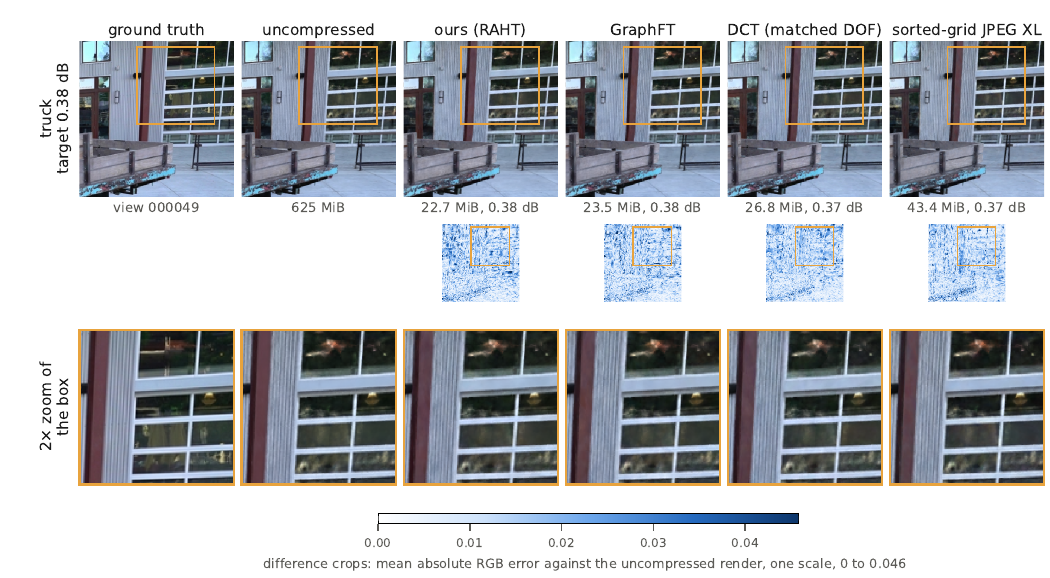}
\caption{\textit{Truck} at PSNR drops near the target of 0.38~dB for every codec, drawn as Figure~\ref{fig:visual}. All files have 16-bit geometry.}
\label{fig:crops}
\Description{Six columns: ground truth, uncompressed, our codec, GraphFT, DCT and the sorted-grid JPEG XL baseline. Rows show a crop, its error map and a zoomed window.}
\end{figure*}

\paragraph{Files of the visual examples.} The files in Figures~\ref{fig:visual} and~\ref{fig:crops} were encoded for these figures and are not points of the rate--distortion curves. For each codec, the step or the JPEG~XL distance was interpolated from the measured files, a few settings around it were encoded, and the file whose drop is nearest to the target is shown. On \textit{truck}, our file takes 22.7~MiB, and the file of the baseline takes 43.4~MiB.

\subsection{Coders and Baselines}
\label{app:baselines}
\paragraph{Standard geometry coders.} Draco 1.5.7 receives every triangle as one point, where the anchor is the position and the six offset values are an attribute. Its k-d tree method at the slowest speed setting gives the smallest files. G-PCC (TMC13 version 22) codes the anchors with its lossless octree and the common test conditions for lossless geometry. Each offset value is shifted by its minimum in the scene and coded as a 16-bit reflectance with the lossless predicting transform. The software takes one such value per point, so there are six runs. The reported size is the complete file of the first run, the attribute parts of the other five, and 24 bytes for the six shifts. The standard allows several attributes in one file, which would add only their parameter sets. The direct coding mode and the levels of detail (12 or none) were varied, and the smallest result is used. Every run of both tools was decoded and compared with its input. Both tools return the triangles in their own order, to which the attributes can be moved before they are coded, so this order adds no cost.

\paragraph{Sorted-grid JPEG XL baseline.} The grid is the smallest square that holds all triangles. The sort compares the triangles by the centroid, the 48 SH coefficients in the gray frame, $\sigma$, and the opacity, each normalized to zero mean and unit variance. It runs until its improvement is below $10^{-5}$ and its smallest blur radius is 1, which are its default settings. Empty cells take part in the sort with the mean of each value, and a lossless mask image marks them. Each of the nine integer coordinates is a lossless image, each SH coefficient and $\sigma$ is a lossy image of 32-bit floats that is scaled to values between 0 and 1, and the opacity is a lossless 8-bit image. In contrast to GSICO, the baseline uses the sorting method of Morgenstern et al., does not remove or cluster primitives, keeps the chroma of all SH degrees, and uses one distance for all lossy images. The images are coded with the JPEG~XL encoder of the imagecodecs library (version 2025.3.30) at effort 5. Three to six distances between 0.16 and 14 were used per scene, so that the target is always between two measured files. Lower geometry depths help this baseline on \textit{treehill} ($17.37$ to $19.53\times$) and \textit{room} ($15.89$ to $16.34\times$) and change its ratio by at most 2\% on \textit{truck} and \textit{bonsai}. These ratios stay far below those of our 16-bit files.

\paragraph{Direct coder.} The format follows the released code of GoDe at the commit that is cited in Section~\ref{sec:related-work}. The centroids are sorted on a grid of 21 bits per axis. There is one 8-bit quantizer each for the SH coefficients of degree 0, those of the higher degrees, and the opacity after the sigmoid. Every array is one Zstandard stream at level 22, with and without long matches, and the smaller stream is kept. The geometry and the appearance have one trained dictionary of up to 256~KiB each, which are counted in the size. For the comparison in Section~\ref{sec:external}, our codec was also run at the steps 0.01875 and 0.009375.

Two variants without a dictionary keep the smaller one of the checkpoint order and the Morton order. With one pair of quantizer limits per channel, the files are $5.15$--$5.82\times$ smaller than the trained models (mean $5.35\times$). With three pairs, i.e., for the SH coefficients of degree 0, those of the higher degrees, and the opacity, they are $5.64$--$6.65\times$ smaller (mean $5.97\times$). The PSNR drop of both variants is at most 0.055~dB. Our files reach this drop on the same two scenes, \textit{counter} and \textit{garden}, where they need 0.595 and 0.686 of the bytes of the first variant, and 0.638 and 0.725 of those of the second one.

\subsection{GoDe}
\label{app:gode}
\paragraph{Settings.} The released code was run at the same commit and without changes, with PyTorch 2.4.0 and NumPy 2.4.3 instead of 2.5.1 and 1.26.4. It takes eight levels from 16 pruning steps, and the coarsest level has 300{,}000 triangles on Mip-NeRF~360 and 100{,}000 on the other two datasets. The first setting is the released configuration with the full images, since the released configurations use smaller images on Mip-NeRF~360 than our evaluation. The second one is the released configuration as it is, and the third one is the defaults of the code, which correspond to the training of our models. Deep Blending has no released configuration and uses the defaults. On \textit{train} and \textit{truck}, the released configuration already uses the full images, so the first two settings are the same run. The second and the third setting were added post hoc, in order to test if the five missed targets come from the setting. The sides in Table~\ref{tab:gode} are the same under every setting (Table~\ref{tab:gode-settings}). If only measured files are compared, i.e., the smallest file of each method within the target, \textit{flowers} is the only scene that changes sides, with 30.43~MiB for our codec and 39.89~MiB for GoDe.

\paragraph{Metric.} The PSNR formula of GoDe and ours differ by up to 0.26~dB on its levels. With its formula, our renders agree with its own scores within 0.01~dB.

\paragraph{Check against the published results.} The complete recipe of GoDe, i.e., the training and the compression, was run on \textit{train} and \textit{truck} and compared with the published average of these two scenes (Table~S7 of \cite{disario2026gode}, version~5). These two models are separate from our 13 trained models. The prespecified criterion was a PSNR within 0.2~dB and a size within 10\% at all eight levels, and it is not met (Table~\ref{tab:gode-check}). The four finer levels are 0.01--0.11~dB above the published PSNR and their files are 1--8\% larger, but the four coarser levels are 0.21--0.96~dB lower and 17--23\% smaller. The published text (Section~S2.3) and the released scripts use 100{,}000 triangles in the coarsest level on these scenes. However, if the triangle counts of the levels have equal ratios and a triangle takes 236 bytes, the uncompressed sizes in Table~S5 of the same paper correspond to about 150{,}000. With this number, which is our inference, seven of the eight levels are within both limits, and the coarsest one is 0.203~dB lower. Section~\ref{sec:gode} uses the values of the released scripts. On our 13 models, the finest level of GoDe has an average PSNR, by our formula, of 26.30~dB on Mip-NeRF~360, 22.88~dB on Tanks and Temples, and 29.00~dB on Deep Blending in the first runs, and the published values are 26.42, 22.72, and 29.02~dB.

\paragraph{Our codec on the triangles of GoDe.} The triangles come from the first run of each scene, and the curve of GoDe is the setting of Table~\ref{tab:gode}, which is another run on \textit{garden}, \textit{room}, \textit{stump}, and \textit{treehill}. Without these four scenes, our files are still smaller at levels 2 and 4 in all 18 cases, with a mean ratio of 0.617 to the progressive files. Against the files of GoDe that hold one level, our files need 0.462--0.825 of the bytes at levels 2 and 4 (mean 0.648), and they are smaller on 6 of 13 scenes at level~7.

\subsection{Controls, Timing, and Platforms}
\label{app:timing}
\paragraph{Permuted attributes.} The permutation is drawn on the triangles in canonical order with the default generator of NumPy (PCG64) and the seed 20261007. The canonical order depends on the checkpoint only for 638 triangles that share all nine integers with another triangle (Appendix~\ref{app:format}), so the assignment of these triangles can change with the order of the input. RAHT and GraphFT use the same permutation at every step. The four further permutations for RAHT use the seeds 20261008--20261011 and the two steps around the target drop of the first permutation, and all of them bracket the target on every scene. The five values of $L$ on one scene differ by at most 4.7 points.

\paragraph{GraphFT\@.} The block coder in Table~\ref{tab:transforms} is applied to each SH degree of GraphFT separately, and a simpler form is used where its estimated size is smaller (Appendix~\ref{app:format}). When the block coder is used everywhere, the ratios of GraphFT change by less than 0.001, and the same 12 scenes meet the criterion of Section~\ref{sec:support-control}. The eigenvectors of a graph Laplacian are not unique. For that reason, both sides fix the sign of every eigenvector, and equal eigenvalues get a basis that depends only on the space that they span. The decoder spends 53--58\% of the decoding time on the patches and 20--23\% on the eigendecompositions.

\paragraph{Timing.} The times were measured on nodes with two Intel Xeon Gold 6252 processors. The evaluated decoder quantizes and sorts the decoded triangles again before it builds the octree. The leaner routine in Table~\ref{tab:supports} uses the decoded integers in their order. With it, the octree takes 1.2--1.8~s instead of 5.6--8.7~s, and the decoding takes 17.3--37.9~s instead of 21.5--44.1~s. The two routines were timed in one interleaved run. Table~\ref{tab:timing} is a separate run of the evaluated code. The decoding times of the two runs differ by at most 7\% on 11 scenes, and by 20\% and 24\% on \textit{bonsai} and \textit{stump}, so ratios are taken only within one run. The peak memory of the three trees is the same within 0.04~GiB. The JPEG~XL baseline was timed at the measured distance whose drop is nearest to the target (0.37--2.5), and it needs 3.5--4.4~GiB for encoding and 3.9--5.4~GiB for decoding. The timer of GoDe includes reading the files from the disk and stops after the GPU has finished, while our decoder starts with the file in memory.

\paragraph{Platforms.} All 13 scenes were encoded and decoded at the fixed step on Linux with Python 3.11.15, NumPy 2.4.3, and Numba 0.67.0, and on Windows~11 with Python 3.11.4, NumPy 2.2.6, and Numba 0.64.0. Each system decoded the file that it had written. The number of bytes of the file, the sort axis, and a SHA-256 value over all decoded arrays are the same on every scene. The eigenvectors of GraphFT were checked on one cluster only.

\section{Format and Conventions}
\label{app:format}
All integers in the file are little-endian, and $\mathrm{round}$ takes a half to the nearest even integer.

\begin{figure}[t]
\centering
\begin{tikzpicture}[dia, x=0.2895cm, y=1cm]
\fill[black!45] (0,0) rectangle (0.10,0.55);
\fill[geomc!70] (0.16,0) rectangle (15.24,0.55); \fill[appc!75] (15.30,0) rectangle (27.05,0.55); \fill[opac!75] (27.11,0) rectangle (29.18,0.55);
\node[text=white] at (7.7,0.275) {\textbf{geometry} 15.12\,MiB}; \node at (21.2,0.275) {\textbf{appearance} 11.81\,MiB}; \node[lab, anchor=south east, inner sep=0pt] at (29.18,0.62) {opacity 2.09\,MiB};
\node[lab, anchor=south west] at (0,0.57) {header, about 5.6\,KiB};
\draw[black!35, line width=0.4pt] (0.16,0) -- (0,-0.5) (15.24,0) -- (13.9,-0.5) (15.30,0) -- (14.5,-0.5) (27.05,0) -- (29.18,-0.5);
\draw[geomc, fill=geomc!14] (0,-1.05) rectangle (4.4,-0.5); \node[lab, align=center] at (2.2,-0.775) {anchor\\ gaps};
\foreach \i/\t in {0/{$e_{1x}$},1/{$e_{1y}$},2/{$e_{1z}$},3/{$e_{2x}$},4/{$e_{2y}$},5/{$e_{2z}$}} {\draw[geomc, fill=geomc!14] ({4.4+\i*1.583},-1.05) rectangle ({5.983+\i*1.583},-0.5); \node[lab] at ({5.19+\i*1.583},-0.775) {\t};}
\foreach \i/\t in {0/{$Y_0$},1/{$C_0$},2/{$Y_1$},3/{$C_1$},4/{$Y_2$},5/{$C_2$},6/{$Y_3$},7/{$C_3$},8/{$\sigma$}} {\draw[appc, fill=appc!14] ({14.5+\i*1.631},-1.05) rectangle ({16.131+\i*1.631},-0.5); \node[lab] at ({15.32+\i*1.631},-0.775) {\t};}
\node[derived, anchor=north, text width=7.9cm] at (14.6,-1.28) {\textbf{not in the file:} triangle order, octree, patches, transform basis.\\ The decoder rebuilds what it needs from the geometry segment.};
\end{tikzpicture}
\caption{The compressed file of \textit{truck} at the fixed step of 0.15 (29.02~MiB), with segment widths to scale. The lower row lists what each segment holds, not to scale: $e_1,e_2$ are the two offsets, $Y_d$ and $C_d$ are the gray and chroma coefficients of SH degree $d$.}
\label{fig:container}
\Description{A bar divided into a header, geometry, appearance and opacity in proportion to their sizes, with the contents of the geometry and appearance segments listed below it.}
\end{figure}
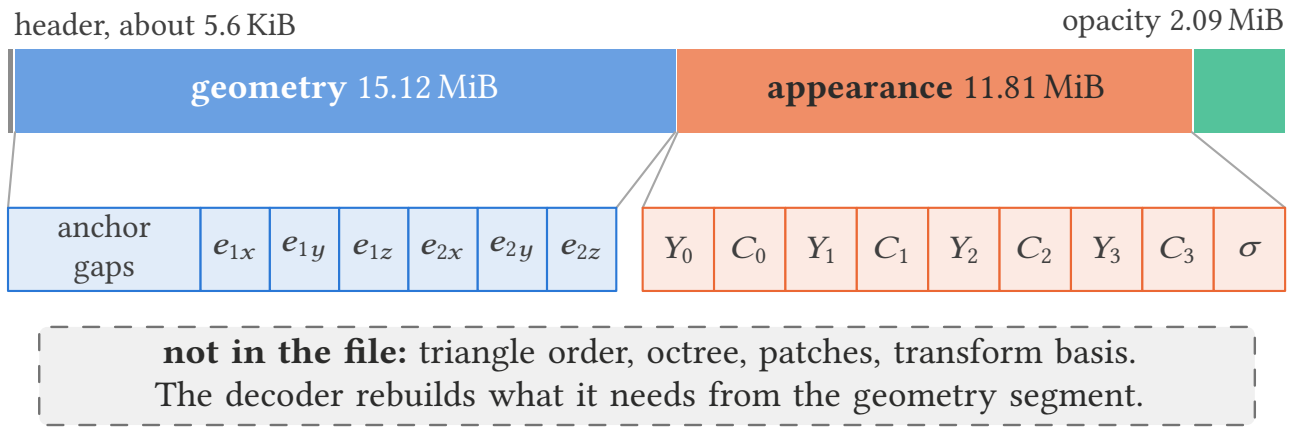

\paragraph{File.} The file starts with eight identification bytes, a version number and the length of the header (32 bits each), and the header, which is a text in JSON format of about 5.6~KiB. The geometry, appearance, and opacity segments follow in this order, and each one starts with its length in 64 bits (Figure~\ref{fig:container}). The header holds the bounding box and the grid step of each axis as 64-bit floats, the depth $b$, the sort axis, the range of the opacity, the active SH degree, the shapes of the fields, and the number of bytes of each part. The step $\Delta$ and the chosen form of each sub-attribute are written in the appearance segment. Algorithm~\ref{alg:decode} lists the steps of the decoder.

\begin{algorithm}[t]
\caption{Decoding}
\label{alg:decode}
\small
\begin{algorithmic}[1]
\Require the file
\Ensure a standard Triangle Splatting checkpoint
\State read the header: bounding box, depth $b$, sort axis, opacity range
\State decode the gaps; their running sum gives the Morton code of each $A$
\State decode the offset columns; on the sort axis, add the first offset to the second; on the other axes, undo the zigzag code
\State $B\gets A+(B-A)$, \; $C\gets A+(C-A)$ \Comment{the integer vertices $Q$}
\State $T\gets$ octree of the integer centroids of $Q$ \Comment{same as encoder}
\For{each sub-attribute, gray before chroma}
  \State read $\Delta$ and decode the symbols $s$; \; $\hat X\gets\mathrm{RAHT}_T^{-1}(s\,\Delta)$
\EndFor
\State merge the degrees and rotate the color back to RGB
\State decompress and dequantize the opacity
\State $\hat V\gets$ dequantize $Q$
\State write $\hat V$, SH color, $\sigma$ and opacity in canonical order
\end{algorithmic}
\end{algorithm}

\paragraph{Vertex grid.} If all vertices have the same coordinate on an axis, the grid step of this axis is set to 1, so every integer is 0. On the 16-bit grid, two vertices of a triangle meet in one point for 459 of the 46.6 million triangles in the 13 scenes, and 451 of these triangles are in \textit{train}. These triangles have no area and are missing in the image, but they stay in the file.

\paragraph{Order of the vertices and the triangles.} The vertices of a triangle are sorted by their coordinate on the sort axis, and ties are broken by the other two axes in the order $x,y,z$. If two sort axes give the same number of bytes, the first one is used. Triangles with the same anchor are sorted by their offsets, and triangles with the same nine integers keep the order of the checkpoint, which is the case for 638 of the 46.6 million triangles. The geometry segment therefore does not depend on the order of the checkpoint, while the SH coefficients, $\sigma$, and the opacity can depend on it for these triangles. Without quantization, the reordering of the triangles and vertices changes the average PSNR of a scene by less than 0.00003~dB.

\paragraph{Anchor gaps.} The Morton code interleaves the bits of the three coordinates, where $x$ has the lowest position. The code before the first triangle is 0, so the first gap is the first code itself. The class of a gap is its bit length, and a gap of 0 has class 0. The class of the previous gap is the context, and it is 0 for the first triangle. For classes of 2 and more, the bit after the leading one is coded with the class as its context, and the bits below it are stored as they are.

\paragraph{Offsets.} On the sort axis, the first offset is stored without a sign, and the second one is stored as its difference from the first. On the other two axes, a signed integer $n$ is mapped to a non-negative one with the zigzag code $2n$ for $n\geq 0$ and $-2n-1$ for $n<0$. Each of the six columns is as wide as its largest value. If a column has more than 12 bits, its lowest bits are stored as they are, and the 12 highest bits are modeled. The context is the bit length of the modeled part in the previous triangle, and it is 0 for the first triangle.

\paragraph{rANS tables.} There is one table per context, and its frequencies sum to $2^{15}$. The counts are scaled and rounded down, but every symbol that occurs gets at least 1. If the sum is then too small, the remainder is added to the most frequent symbol. If the sum is too large, the excess is taken from the symbols in decreasing order of their counts, where each symbol keeps at least 1, until the sum is correct. Two symbols with equal counts are taken in the order of their values. A table has at most 4096 symbols, so this is always possible. A context with a single symbol gives it all $2^{15}$ slots. The coder has a 32-bit state with a lower bound of $2^{23}$ and writes single bytes. The tables are compressed with Zstandard at level 19 and stored before the symbols.

\paragraph{Color frame.} The gray axis and the two chroma axes are
\begin{equation}
\begin{bmatrix} Y\\ C_1\\ C_2\end{bmatrix}=
\begin{bmatrix} 1/\sqrt3 & 1/\sqrt3 & 1/\sqrt3\\ 1/\sqrt2 & 0 & -1/\sqrt2\\ -1/\sqrt6 & 2/\sqrt6 & -1/\sqrt6\end{bmatrix}
\begin{bmatrix} R\\ G\\ B\end{bmatrix},
\label{eq:color}
\end{equation}
and the decoder uses the transposed matrix. The same rotation is applied to every SH coefficient. The parameter $\sigma$ is coded as it is stored in the model, i.e., before the activation function of the renderer.

\paragraph{Trees.} For the integer vertices $q_0,q_1,q_2$ of a decoded triangle, each coordinate of the centroid is $\lfloor (q_0+q_1+q_2+1)/3\rfloor$, which is the nearest integer to the mean. The triangles are sorted by the Morton code of this point, and the triangles in one voxel keep their canonical order. They are numbered from 0, and the number is appended to the Morton code with as many bits as the fullest voxel of the scene requires. The merges remove one bit of this key at a time from the lowest bit, so triangles in one voxel are merged first. A node without a sibling moves up unchanged. The coefficients are stored with the root first and then from the coarsest to the finest merge, in the order of the keys within a merge level. The key of the anchor octree is the Morton code of the anchor, and the key of the pair tree is the place of the triangle in the canonical order, counted from 0.

\paragraph{Lossless forms.} A sub-attribute is stored as a dense array, a zero-run code, a block Huffman code, or a context-adaptive binary arithmetic code, whichever has the smallest estimated size, and the segment is then compressed with DEFLATE. The estimate is the size of the arrays and their description before DEFLATE. At $\Delta=0.15$, the sizes after DEFLATE select the same form for all 117 sub-attributes of the 13 scenes. At this step, the entropy stage needs 14.5\% fewer appearance bytes than the block Huffman code followed by DEFLATE, and the complete file is 6.0\% smaller (means over the 13 scenes).

\paragraph{Arithmetic coder.} The symbols are coded one node after another, and all channels of the sub-attribute are coded at each node. A symbol is split into a zero flag, a sign, and its magnitude minus one, which is written as a unary code of up to 12 bits and then as an Exp-Golomb code of order 0 for the rest. The unary bits and the zero flag use the same context: the merge level, the magnitude of the same channel at the previous node of this level (0, 1, 2, or at least 3) and, for chroma, the magnitude of the first gray coefficient of the same node and SH degree in the same four classes. The sign has one context per sub-attribute. The Exp-Golomb bits are not modeled, and their length is written with ones and a final zero. Each probability is the mean of two estimates with 15 bits, which start at one half and move by $1/16$ and $1/128$ of the error after each bit. The probability that is used is kept between 64 and $2^{15}-64$. The coder is a binary range coder with a 32-bit range and carry propagation. The range is extended by one byte when it falls below $2^{24}$, and five bytes are written at the end. All probabilities are reset at the start of a sub-attribute. The gray group of an SH degree is coded before its chroma group.

\paragraph{Opacity.} The logits are quantized to 256 uniform levels between the smallest and the largest finite value of the scene, and values outside this range are clipped to it. If all values are equal, every code is 0, and the decoder returns this value.

\paragraph{GraphFT and DCT\@.} The centroids are visited in Morton order, and each centroid that has no patch yet forms one with its 15 nearest unassigned centroids. Ties in the Morton order are broken by the coordinates of the centroid and then by those of the vertices. The last patch holds the triangles that are left, so it can have fewer than 16. All edges of the spanning tree have the weight 1, and the graph Laplacian is normalized. The step of the coefficient $k=0,\dots,n-1$ of a patch with $n$ triangles is $\Delta\,(1+\alpha\,(k/(n-1))^{\beta})$, where $\alpha=3$ and $\beta=1.75$ for the SH coefficients and $\alpha=1.5$ and $\beta=1.1$ for $\sigma$. A patch with one triangle ($n=1$) uses the step $\Delta$. RAHT and the DCT use the same step for all coefficients. For $N$ triangles, the image of the DCT has a width of $\lceil\sqrt N\,\rceil$, rounded up to a multiple of 16. Its height is also a multiple of 16, and the cells after the last triangle repeat its value. The coefficients of these cells are part of the file. The DCT is orthonormal, and the coefficients of a block are read in zigzag order.

\section{Geometry Precision and Sensitivity}
\label{app:sensitivity}
\begin{figure*}[t]
\centering
\includegraphics[width=0.93\textwidth]{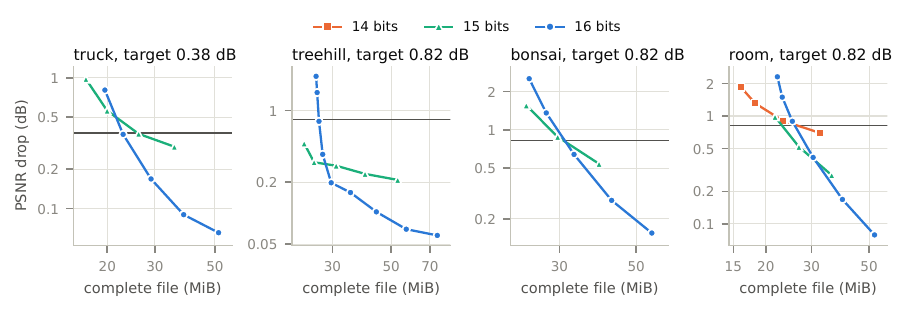}
\caption{Ablation of the geometry depth with the final codec: PSNR drop against the complete file. At the finest steps, 16 bits reaches smaller drops than 15 bits on every scene. The 14-bit files were made for \textit{room} only. On \textit{treehill}, the 15-bit curve ends before the target, so its ratio is a lower bound.}
\label{fig:depth}
\Description{Four panels, one per scene, with one curve per geometry depth. At the finest steps the 16-bit curves reach smaller drops than the curves with fewer bits.}
\end{figure*}

\paragraph{Geometry depth.} Figure~\ref{fig:depth} compares geometry depths with the final codec on four scenes. At a step of 0.075, the drop is 0.21--0.54~dB at 15 bits and 0.07--0.28~dB at 16 bits. At the target drop, 15 bits gives a smaller file on \textit{room} ($32.8$ against $29.3\times$) and \textit{treehill} (more than $37.2$ against $32.7\times$). The value of \textit{treehill} is a lower bound, because its coarsest file at 15 bits has a drop of only 0.48~dB. The two depths are nearly equal on \textit{bonsai} ($23.4$ against $23.2\times$), and 15 bits gives a larger file on \textit{truck} ($24.2$ against $27.5\times$). The codec uses 16 bits on every scene, because this depth supports the finer quality levels and makes all comparisons use the same geometry.

\paragraph{Different depths for the anchor and the offsets.} Split grids, where either the anchor or the offsets have more bits, were tested on the same four scenes without the vertex sort. Each split grid was compared with a uniform grid that has the same number of raw bits and the same appearance step, with a base depth of 15 bits on \textit{room} and 16 bits on the other three scenes. In all 20 pairs, the sizes of the complete files are within 0.25\% of each other, and the split grid loses 0.017--0.335~dB more.

\paragraph{Share of the error.} On \textit{bonsai} and \textit{room} at a step of 0.075, one model was rendered with only the attributes compressed, one with only the geometry compressed, and one with both. The mean squared error was computed against the render of the uncompressed model, and also against ground truth after the error of the uncompressed model is subtracted. In both ways, the model with only the attributes compressed has 57--79\% of the error of the model with both. The sum of the two single errors differs from the error of the model with both by less than 6\% of this error.

\begin{figure*}[t]
\centering
\includegraphics[width=\textwidth]{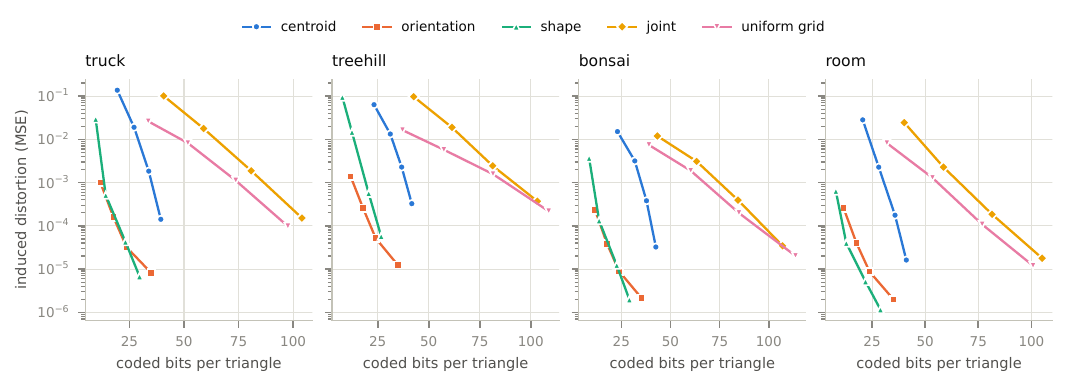}
\caption{Render error against coded bits for the centroid, the orientation, and the shape of a triangle, for the three parts quantized together (joint), and for the vertex grid. The centroid needs the most bits of the three parts at a given error. The error is the mean squared error against the render of the uncompressed model, for RGB values between 0 and 1, averaged over the test views. All bits are measured after Zstandard. The panels share one error axis.}
\label{fig:sensitivity}
\Description{Four panels, one per render scene, plotting induced render distortion on a log axis against coded bits per triangle.}
\end{figure*}

\paragraph{Sensitivity of the parts of a triangle.} The vertices of a triangle can also be described by a centroid, an orientation, and a shape. We quantized one part at a time on the same four scenes and kept the other two exact. The render error is the mean squared error between the images before and after the quantization, and all parts are coded with Zstandard. The centroid is the most sensitive part (Figure~\ref{fig:sensitivity}). At 24 and 28 bits per triangle, the errors of all three parts can be read in seven of the eight cases, where the logarithm of the error is interpolated linearly in the bits. In these cases, the error of the centroid is 1043--2731 times the smaller one of the other two errors and 344--1453 times the larger one. On \textit{treehill} at 28 bits, only the orientation can be compared, and the ratio is 807.

\paragraph{Separate parts against the vertex grid.} When the depths of the three parts are increased together, they need 1.110--1.235 times the rate of the vertex grid at equal render error. When the depth of each part is chosen by its own sensitivity, they need 4--13\% fewer bits than the vertex grid at the finest rate. At a coarser rate, this advantage remains only on \textit{bonsai}, while on \textit{truck} and \textit{room} the separate parts need 19\% and 3\% more bits. On \textit{treehill}, no ratio can be read at this rate, because the coarsest vertex grid already has a smaller render error than the separate parts. All of these results use Zstandard for both forms. With the final geometry coder, the 16-bit vertex grid needs 46--53 bits per triangle on these scenes, while the separate parts need 63--72 bits and have a larger render error. For that reason, the codec uses the vertex grid.

\section{Storing Less Data}
\label{app:less-data}
\paragraph{Fewer triangles.} On all 13 scenes, 30\% or 50\% of the triangles were removed before the compression, either those with the lowest opacity or one random set per scene and fraction. When half of the triangles are removed, the share of geometry changes by at most 1.3 points at a step of 0.15. The pruned models of \textit{truck}, \textit{treehill}, \textit{bonsai}, and \textit{room} were rendered without compression and without retraining. Removing 30--50\% of the triangles costs 0.87--8.22~dB, which is above the target drop on each of them. For that reason, the codec does not prune. Methods that prune and then recompute the attributes could avoid a part of this loss, but they need the training cameras \cite{ramlot2026potr}.

\paragraph{Fewer SH coefficients.} Our codec was run without the coefficients of degree 3, and without degrees 2 and 3, on all scenes and at all steps of the main comparison. Without degree 3, it reaches the target drop on only four scenes, where the files need 0.992--1.075 of the bytes of the complete codec. Without degrees 2 and 3, it reaches the target only on \textit{flowers} and \textit{treehill}, and the files are at most 1\% smaller. On these two scenes, degree 3 has almost no effect on the PSNR of the test views, and at small drops its removal gives smaller files. For example, the file of \textit{flowers} at a step of 0.15 takes 42.8~MiB without degree 3, at a drop of 0.032~dB, while the complete file takes 50.0~MiB at a drop of 0.115~dB. An encoder without images cannot measure on which scenes a lower degree is sufficient, so the codec keeps all degrees.

\paragraph{Vector quantization.} On \textit{truck}, \textit{treehill}, \textit{bonsai}, and \textit{room}, the 45 coefficients of degrees 1--3 of each triangle were replaced by one of 256, 2048, or 16{,}384 entries from k-means, while degree 0 and $\sigma$ were coded with our codec at four steps between 0.15 and 1.2. On \textit{truck}, \textit{bonsai}, and \textit{room}, our files need 0.845--1.016 of the bytes at the same drop. On \textit{treehill}, our files need 0.812--0.984 of the bytes at drops of 0.19--0.36~dB, but 1.05--1.65 times the bytes at drops below 0.15~dB.

\section{Ideas Tested and Not Adopted}
\label{app:mechanisms}
Three ideas for the graphs of GraphFT were tested without rendering, by comparing the bytes at equal error of the coefficients at a step of 0.15. The prespecified criterion for an idea was at most 0.95 of the appearance bytes on at least 10 of 13 scenes. None of them meets it. The single ideas were tested on four scenes first, where at most one scene reached 0.95, and the combination of the first two reached it on at most 2 of the 13 scenes.

\paragraph{Normals and segmentation.} The first idea uses the angle between the triangle normals to weight the edges of the patch graphs. The second one builds the patches inside regions of similar orientation. On four scenes, they need 0.972 and 0.980 of the bytes on average, and both together need 0.970 on the 13 scenes. If every pair of triangles in a patch is connected, the combination needs 0.967.

\paragraph{Chroma basis from the gray channel.} The third idea uses the decoded gray coefficients to weight the graph of the chroma coefficients. The coded files need 7--14\% more bytes for the chroma coefficients at equal chroma error on four scenes.

\section{Per-Scene Results}
\label{app:per-scene}
Table~\ref{tab:timing} reports the coding times of RAHT and GraphFT. Tables~\ref{tab:parts} and~\ref{tab:component-shares} list the sizes and the shares of the parts of the files, and Table~\ref{tab:permutations} lists the five permutations. For GoDe, Table~\ref{tab:gode-settings} compares the settings, Table~\ref{tab:gode-check} checks the code against the published results, and Table~\ref{tab:gode-hybrids} lists our codec on its triangles.
\begin{table*}[t]
\centering
\caption{Encoding and decoding time in seconds at the fixed step of 0.15, with eight threads on a CPU. Both codecs use the same geometry stream. Each entry is the median of three repeats, which were interleaved on one node per scene, with the range in brackets.}
\label{tab:timing}
\small
\setlength{\tabcolsep}{4pt}
\begin{tabular}{@{}lrrrrrr@{}}
\toprule
 & & \multicolumn{2}{c}{ours (RAHT)} & \multicolumn{2}{c}{GraphFT} & \\ \cmidrule(lr){3-4} \cmidrule(lr){5-6}
scene & M tri. & encode & decode & encode & decode & decode ratio \\
\midrule
\multicolumn{7}{@{}l}{\emph{Mip-NeRF 360, 0.82~dB}} \\
bicycle & 3.86 & 93.8 (93.5--94.7) & 30.6 (30.4--30.9) & 310 (309--311) & 238 (237--238) & 0.129 \\
bonsai & 3.20 & 78.3 (77.8--78.3) & 30.6 (30.4--30.8) & 259 (259--260) & 203 (202--203) & 0.151 \\
counter & 3.54 & 85.4 (85.0--87.0) & 29.6 (29.4--30.1) & 289 (289--322) & 225 (225--254) & 0.132 \\
flowers & 3.89 & 99.6 (97.6--100.1) & 43.3 (42.8--43.6) & 299 (299--299) & 225 (225--225) & 0.193 \\
garden & 3.88 & 101.8 (100.8--101.9) & 46.0 (45.7--46.0) & 334 (315--349) & 241 (240--271) & 0.190 \\
kitchen & 3.41 & 81.4 (81.1--82.6) & 27.5 (27.4--28.0) & 278 (277--278) & 215 (215--216) & 0.128 \\
room & 3.36 & 76.6 (75.3--76.7) & 26.7 (26.5--26.7) & 287 (260--287) & 226 (201--227) & 0.118 \\
stump & 3.91 & 110.1 (110.0--111.2) & 39.2 (38.6--39.5) & 312 (306--345) & 223 (223--242) & 0.176 \\
treehill & 3.88 & 96.9 (96.1--98.1) & 43.8 (43.6--44.1) & 311 (310--343) & 238 (236--267) & 0.184 \\
\midrule
\multicolumn{7}{@{}l}{\emph{Tanks and Temples, 0.38~dB}} \\
train & 3.49 & 80.1 (80.1--80.2) & 37.2 (37.1--37.2) & 262 (262--264) & 201 (201--203) & 0.185 \\
truck & 2.78 & 63.6 (63.6--64.5) & 21.2 (21.2--21.6) & 226 (226--226) & 176 (176--176) & 0.121 \\
\midrule
\multicolumn{7}{@{}l}{\emph{Deep Blending, 0.12~dB}} \\
drjohnson & 3.67 & 84.1 (83.5--84.5) & 29.1 (29.0--29.5) & 287 (287--287) & 223 (222--223) & 0.131 \\
playroom & 3.73 & 86.8 (86.5--87.5) & 30.8 (30.8--30.9) & 300 (299--316) & 234 (234--238) & 0.132 \\
\bottomrule
\end{tabular}
\par\smallskip
\footnotesize The time is measured from the model in memory to the bytes of the file and back, without reading or writing the disk. The encoding includes the search over the three sort axes. Three checks in our encoder that a codec does not need are left out: the comparison of the triangles before and after the vertex sort, the measurement of the geometry error, and the decoding of the geometry stream for verification.
\end{table*}

\begin{table*}[t]
\centering
\caption{The parts of the files at each dataset's target drop, in MiB, for the proposed codec and the sorted-grid JPEG~XL baseline. The last column is the part of the difference between the two totals that comes from the geometry.}
\label{tab:parts}
\small
\setlength{\tabcolsep}{4pt}
\begin{tabular}{@{}lrrrrrrrrrrr@{}}
\toprule
 & \multicolumn{6}{c}{ours} & \multicolumn{4}{c}{sorted-grid JPEG~XL baseline} & geometry's \\ \cmidrule(lr){2-7} \cmidrule(lr){8-11}
scene & anchors & offsets & geometry & appear. & opacity & total & geometry & appear. & opacity & total & share (\%) \\
\midrule
\multicolumn{12}{@{}l}{\emph{Mip-NeRF 360, 0.82~dB}} \\
bicycle & 6.63 & 18.51 & 25.15 & 2.89 & 2.68 & 30.72 & 46.11 & 11.99 & 2.45 & 60.60 & 70 \\
bonsai & 5.15 & 15.18 & 20.33 & 8.69 & 2.09 & 31.11 & 34.90 & 12.69 & 1.90 & 49.53 & 79 \\
counter & 5.96 & 17.61 & 23.57 & 5.05 & 2.42 & 31.05 & 41.99 & 12.42 & 2.24 & 56.69 & 72 \\
flowers & 6.74 & 18.93 & 25.67 & 1.67 & 2.76 & 30.11 & 47.28 & 8.42 & 2.67 & 58.42 & 76 \\
garden & 6.84 & 20.31 & 27.15 & 7.74 & 2.63 & 37.53 & 48.14 & 18.70 & 2.45 & 69.33 & 66 \\
kitchen & 5.00 & 15.94 & 20.95 & 9.93 & 2.32 & 33.20 & 37.51 & 17.82 & 2.27 & 57.64 & 68 \\
room & 4.75 & 14.42 & 19.17 & 4.40 & 2.26 & 25.84 & 36.28 & 9.32 & 2.02 & 47.66 & 78 \\
stump & 6.02 & 17.29 & 23.31 & 3.07 & 2.74 & 29.12 & 47.77 & 13.29 & 2.55 & 63.65 & 71 \\
treehill & 6.09 & 17.12 & 23.22 & 0.72 & 2.72 & 26.66 & 44.89 & 2.76 & 2.58 & 50.28 & 92 \\
\midrule
\multicolumn{12}{@{}l}{\emph{Tanks and Temples, 0.38~dB}} \\
train & 3.08 & 11.09 & 14.17 & 6.70 & 2.55 & 23.43 & 32.54 & 16.21 & 2.27 & 51.08 & 66 \\
truck & 3.56 & 11.56 & 15.12 & 5.55 & 2.09 & 22.76 & 29.65 & 12.18 & 1.94 & 43.82 & 69 \\
\midrule
\multicolumn{12}{@{}l}{\emph{Deep Blending, 0.12~dB}} \\
drjohnson & 4.81 & 14.95 & 19.76 & 18.17 & 2.65 & 40.59 & 40.52 & 40.44 & 2.47 & 83.48 & 48 \\
playroom & 5.71 & 16.38 & 22.09 & 15.75 & 2.50 & 40.35 & 42.75 & 38.02 & 2.46 & 83.28 & 48 \\
\midrule
mean & 5.41 & 16.10 & 21.51 & 6.95 & 2.49 & 30.96 & 40.79 & 16.48 & 2.33 & 59.65 & 70 \\
\bottomrule
\end{tabular}
\par\smallskip
\footnotesize Anchors and offsets include their frequency tables, and they add up to the geometry within 0.01~MiB. The totals also include the headers and, for the baseline, the mask image. The parts at the target are read as in Table~\ref{tab:component-shares}.
\end{table*}

\begin{table}[t]
\centering
\caption{The parts of our file in percent: at each dataset's target drop, at the fixed step of 0.15, and at a step of 0.0375.}
\label{tab:component-shares}
\small
\setlength{\tabcolsep}{3pt}
\begin{tabular}{@{}lrrrrrr@{}}
\toprule
 & \multicolumn{3}{c}{at the target} & step 0.15 & \multicolumn{2}{c}{step 0.0375} \\ \cmidrule(lr){2-4} \cmidrule(lr){6-7}
scene & geom. & appear. & opac. & geom. & geom. & appear. \\
\midrule
\multicolumn{7}{@{}l}{\emph{Mip-NeRF 360, 0.82~dB}} \\
bicycle & 81.9 & 9.4 & 8.7 & 56.6 & 33.8 & 62.6 \\
bonsai & 65.4 & 27.9 & 6.7 & 61.5 & 36.6 & 59.6 \\
counter & 75.9 & 16.3 & 7.8 & 58.6 & 33.8 & 62.8 \\
flowers & 85.3 & 5.5 & 9.2 & 51.3 & 30.1 & 66.6 \\
garden & 72.4 & 20.6 & 7.0 & 53.6 & 30.8 & 66.2 \\
kitchen & 63.1 & 29.9 & 7.0 & 54.7 & 31.3 & 65.2 \\
room & 74.2 & 17.1 & 8.8 & 63.0 & 36.5 & 59.2 \\
stump & 80.1 & 10.5 & 9.4 & 51.1 & 28.6 & 68.0 \\
treehill & 87.1 & 2.7 & 10.2 & 52.8 & 31.1 & 65.3 \\
\midrule
\multicolumn{7}{@{}l}{\emph{Tanks and Temples, 0.38~dB}} \\
train & 60.5 & 28.6 & 10.9 & 44.7 & 23.6 & 72.1 \\
truck & 66.4 & 24.4 & 9.2 & 52.1 & 29.3 & 66.6 \\
\midrule
\multicolumn{7}{@{}l}{\emph{Deep Blending, 0.12~dB}} \\
drjohnson & 48.7 & 44.8 & 6.5 & 60.4 & 33.1 & 62.5 \\
playroom & 54.8 & 39.1 & 6.2 & 62.6 & 33.7 & 62.5 \\
\bottomrule
\end{tabular}
\par\smallskip
\footnotesize At the target, the total is interpolated as in Table~\ref{tab:ratios}. Each part is then placed between its sizes in the two bracketing files with one common linear weight, which is the weight that gives this total, so the parts sum to the total.
\end{table}

\begin{table}[t]
\centering
\caption{The share $L$ of the appearance saving that RAHT loses (Equation~\ref{eq:loss}), in percent, for five random permutations of the attributes. The column names are the seeds. The first permutation was planned, and the other four are post hoc.}
\label{tab:permutations}
\small
\setlength{\tabcolsep}{3pt}
\begin{tabular}{@{}lrrrrrr@{}}
\toprule
scene & 20261007 & 20261008 & 20261009 & 20261010 & 20261011 & range \\
\midrule
\multicolumn{7}{@{}l}{\emph{Mip-NeRF 360, 0.82~dB}} \\
bicycle & 86.0 & 85.7 & 86.4 & 86.0 & 86.1 & 0.6 \\
bonsai & 112.9 & 113.3 & 113.0 & 113.0 & 113.4 & 0.5 \\
counter & 91.8 & 92.0 & 92.1 & 91.8 & 91.9 & 0.3 \\
flowers & 96.6 & 96.9 & 97.3 & 96.5 & 97.0 & 0.8 \\
garden & 82.8 & 81.9 & 82.7 & 82.2 & 82.2 & 0.8 \\
kitchen & 94.6 & 94.7 & 94.5 & 94.6 & 94.7 & 0.2 \\
room & 93.5 & 94.4 & 94.6 & 94.7 & 95.0 & 1.5 \\
stump & 80.5 & 79.8 & 79.9 & 79.4 & 79.6 & 1.1 \\
treehill & 38.8 & 39.6 & 39.2 & 39.5 & 38.7 & 0.8 \\
\midrule
\multicolumn{7}{@{}l}{\emph{Tanks and Temples, 0.38~dB}} \\
train & 127.1 & 125.9 & 126.9 & 126.4 & 128.4 & 2.5 \\
truck & 95.4 & 95.5 & 95.1 & 95.9 & 95.6 & 0.8 \\
\midrule
\multicolumn{7}{@{}l}{\emph{Deep Blending, 0.12~dB}} \\
drjohnson & 89.7 & 85.6 & 87.5 & 86.1 & 85.3 & 4.4 \\
playroom & 73.8 & 76.4 & 74.5 & 71.7 & 76.4 & 4.7 \\
\bottomrule
\end{tabular}
\end{table}

\begin{table}[t]
\centering
\caption{GoDe under the three tested settings: the size of the progressive file at the target drop and the smallest drop over all levels. The setting that is used in Table~\ref{tab:gode} and Figure~\ref{fig:gode-curves} is bold; n.r.\ means that no level reaches the target.}
\label{tab:gode-settings}
\small
\setlength{\tabcolsep}{4pt}
\begin{tabular}{@{}lrrrrrr@{}}
\toprule
 & \multicolumn{2}{c}{full images} & \multicolumn{2}{c}{released} & \multicolumn{2}{c}{defaults} \\ \cmidrule(lr){2-3} \cmidrule(lr){4-5} \cmidrule(lr){6-7}
scene & MiB & dB & MiB & dB & MiB & dB \\
\midrule
\multicolumn{7}{@{}l}{\emph{Mip-NeRF 360, 0.82~dB}} \\
bicycle & \textbf{n.r.} & $\mathbf{1.02}$ & n.r. & $1.13$ & n.r. & $1.04$ \\
bonsai & \textbf{n.r.} & $\mathbf{1.25}$ & n.r. & $1.30$ & n.r. & $1.43$ \\
counter & \textbf{43.74} & $\mathbf{0.66}$ & 51.37 & $0.74$ & 47.55 & $0.70$ \\
flowers & \textbf{26.78} & $\mathbf{0.25}$ & 27.25 & $0.32$ & 27.24 & $0.25$ \\
garden & n.r. & $1.05$ & n.r. & $1.24$ & \textbf{n.r.} & $\mathbf{1.04}$ \\
kitchen & \textbf{n.r.} & $\mathbf{1.32}$ & n.r. & $1.43$ & n.r. & $1.41$ \\
room & 13.30 & $0.03$ & 13.60 & $0.06$ & \textbf{13.21} & $\mathbf{-0.07}$ \\
stump & 59.24 & $0.64$ & 65.95 & $0.71$ & \textbf{56.08} & $\mathbf{0.62}$ \\
treehill & 10.73 & $-0.30$ & 10.76 & $-0.27$ & \textbf{10.68} & $\mathbf{-0.31}$ \\
\midrule
\multicolumn{7}{@{}l}{\emph{Tanks and Temples, 0.38~dB}} \\
train & \textbf{32.58} & $\mathbf{0.14}$ & \textbf{32.58} & $\mathbf{0.14}$ & 33.31 & $0.14$ \\
truck & \textbf{34.87} & $\mathbf{0.24}$ & \textbf{34.87} & $\mathbf{0.24}$ & 36.48 & $0.24$ \\
\midrule
\multicolumn{7}{@{}l}{\emph{Deep Blending, 0.12~dB}} \\
drjohnson & -- & -- & -- & -- & \textbf{n.r.} & $\mathbf{0.22}$ \\
playroom & -- & -- & -- & -- & \textbf{20.54} & $\mathbf{-0.33}$ \\
\bottomrule
\end{tabular}
\par\smallskip
\footnotesize The columns are the released configuration with the full images, the released configuration as it is, and the defaults of the code. The released configuration already uses the full images on Tanks and Temples, so its two entries there are the same run. Deep Blending has no released configuration.
\end{table}

\begin{table*}[p]
\centering
\caption{GoDe's complete recipe on \textit{train} and \textit{truck} against its published averages (Table~S7 of \cite{disario2026gode}). The PSNR uses the formula of GoDe, the sizes are cumulative in MiB, and the differences are our run minus published. The limits of 0.2~dB and 10\% apply to unrounded values, and the coarsest level with 150{,}000 triangles is 0.203~dB lower.}
\label{tab:gode-check}
\small
\setlength{\tabcolsep}{5pt}
\begin{tabular}{@{}lrrrrrrrrrr@{}}
\toprule
 & \multicolumn{2}{c}{published} & \multicolumn{4}{c}{released scripts (100{,}000 triangles)} & \multicolumn{4}{c}{150{,}000 triangles, even steps} \\ \cmidrule(lr){2-3} \cmidrule(lr){4-7} \cmidrule(lr){8-11}
level & PSNR & MiB & PSNR & diff.\ (dB) & MiB & diff.\ (\%) & PSNR & diff.\ (dB) & MiB & diff.\ (\%) \\
\midrule
0 & 20.87 & 5.00 & 19.91 & $-0.96$ & 3.86 & $-23$ & 20.67 & $-0.20$ & 5.40 & $+8$ \\
1 & 21.59 & 6.87 & 21.01 & $-0.58$ & 5.42 & $-21$ & 21.52 & $-0.07$ & 7.47 & $+9$ \\
2 & 21.97 & 9.44 & 21.64 & $-0.33$ & 7.64 & $-19$ & 22.01 & $+0.04$ & 10.31 & $+9$ \\
3 & 22.24 & 13.06 & 22.03 & $-0.21$ & 10.81 & $-17$ & 22.33 & $+0.09$ & 14.29 & $+9$ \\
4 & 22.43 & 18.14 & 22.44 & $+0.01$ & 18.36 & $+1$ & 22.57 & $+0.14$ & 19.82 & $+9$ \\
5 & 22.58 & 25.30 & 22.64 & $+0.06$ & 26.30 & $+4$ & 22.72 & $+0.14$ & 27.56 & $+9$ \\
6 & 22.67 & 35.30 & 22.77 & $+0.10$ & 37.62 & $+7$ & 22.85 & $+0.18$ & 38.22 & $+8$ \\
7 & 22.72 & 49.26 & 22.83 & $+0.11$ & 53.44 & $+8$ & 22.92 & $+0.20$ & 53.07 & $+8$ \\
\bottomrule
\end{tabular}
\end{table*}

\begin{table*}[p]
\centering
\caption{Our codec at a step of 0.0375 on the triangles of three GoDe levels. \emph{Same triangles}: the GoDe file that holds this one level, whose drop is smaller in all 39 rows. \emph{At our drop}: the size of GoDe at the drop of our file, which can have a different number of triangles.}
\label{tab:gode-hybrids}
\footnotesize
\setlength{\tabcolsep}{4.5pt}
\begin{tabular}{@{}lrrrrrrrrrrr@{}}
\toprule
 & & & \multicolumn{2}{c}{ours} & \multicolumn{2}{c}{GoDe, same triangles} & \multicolumn{3}{c}{GoDe at our drop (MiB)} & \multicolumn{2}{c}{ours\,/\,GoDe at our drop} \\ \cmidrule(lr){4-5} \cmidrule(lr){6-7} \cmidrule(lr){8-10} \cmidrule(lr){11-12}
scene & level & M tri. & MiB & drop (dB) & one level (MiB) & drop (dB) & levels & progressive & one level & progressive & one level \\
\midrule
\multicolumn{12}{@{}l}{\emph{Mip-NeRF 360}} \\
bicycle & 2 & 0.59 & 10.54 & $2.200$ & 18.21 & $2.142$ & 1, 2 & 17.62 & 17.31 & 0.598 & 0.609 \\
 & 4 & 1.39 & 23.60 & $1.609$ & 39.09 & $1.531$ & 3, 4 & 36.17 & 35.14 & 0.653 & 0.672 \\
 & 7 & 3.86 & 59.16 & $1.132$ & 94.48 & $1.024$ & 5, 6 & 67.92 & 65.53 & 0.871 & 0.903 \\
bonsai & 2 & 0.56 & 9.78 & $2.484$ & 16.75 & $2.375$ & 1, 2 & 16.22 & 15.92 & 0.603 & 0.614 \\
 & 4 & 1.24 & 20.05 & $1.747$ & 32.61 & $1.615$ & 3, 4 & 28.82 & 28.00 & 0.696 & 0.716 \\
 & 7 & 3.20 & 45.62 & $1.420$ & 71.52 & $1.252$ & 5, 6 & 45.92 & 44.27 & 0.993 & 1.030 \\
counter & 2 & 0.58 & 11.16 & $1.475$ & 17.83 & $1.448$ & 1, 2 & 17.78 & 17.47 & 0.628 & 0.639 \\
 & 4 & 1.32 & 23.44 & $0.942$ & 35.68 & $0.910$ & 3, 4 & 34.71 & 33.75 & 0.675 & 0.695 \\
 & 7 & 3.54 & 54.55 & $0.703$ & 81.17 & $0.659$ & 5, 6 & 60.20 & 58.26 & 0.906 & 0.936 \\
flowers & 2 & 0.59 & 11.22 & $1.117$ & 17.65 & $1.100$ & 1, 2 & 17.67 & 17.37 & 0.635 & 0.646 \\
 & 4 & 1.39 & 25.38 & $0.645$ & 38.81 & $0.624$ & 3, 4 & 38.04 & 37.02 & 0.667 & 0.686 \\
 & 7 & 3.89 & 63.84 & $0.276$ & 95.31 & $0.249$ & 6, 7 & 84.27 & 81.48 & 0.758 & 0.784 \\
garden & 2 & 0.59 & 11.52 & $2.386$ & 17.99 & $2.362$ & 1, 2 & 18.11 & 17.77 & 0.636 & 0.648 \\
 & 4 & 1.39 & 25.83 & $1.569$ & 38.04 & $1.548$ & 3, 4 & 37.91 & 36.97 & 0.681 & 0.699 \\
 & 7 & 3.88 & 65.92 & $1.077$ & 93.71 & $1.048$ & 6, 7 & 86.45 & 83.71 & 0.763 & 0.788 \\
kitchen & 2 & 0.57 & 10.77 & $2.604$ & 16.29 & $2.532$ & 1, 2 & 16.07 & 15.79 & 0.670 & 0.682 \\
 & 4 & 1.29 & 22.57 & $1.732$ & 32.94 & $1.643$ & 3, 4 & 30.83 & 30.04 & 0.732 & 0.751 \\
 & 7 & 3.41 & 53.13 & $1.447$ & 76.22 & $1.343$ & 5, 6 & 45.27 & 43.88 & 1.174 & 1.211 \\
room & 2 & 0.57 & 8.92 & $0.638$ & 16.47 & $0.567$ & 1, 2 & 15.44 & 15.16 & 0.578 & 0.589 \\
 & 4 & 1.28 & 18.22 & $0.295$ & 32.41 & $0.206$ & 3, 4 & 22.72 & 22.17 & 0.802 & 0.822 \\
 & 7 & 3.36 & 41.76 & $0.142$ & 72.61 & $0.031$ & 3, 4 & 30.69 & 29.84 & 1.361 & 1.399 \\
stump & 2 & 0.60 & 11.18 & $1.751$ & 18.69 & $1.674$ & 1, 2 & 17.79 & 17.49 & 0.628 & 0.639 \\
 & 4 & 1.40 & 25.44 & $1.139$ & 40.81 & $1.044$ & 3, 4 & 35.07 & 34.13 & 0.725 & 0.745 \\
 & 7 & 3.91 & 64.13 & $0.747$ & 99.06 & $0.640$ & 5, 6 & 65.07 & 63.07 & 0.985 & 1.017 \\
treehill & 2 & 0.59 & 10.63 & $0.152$ & 18.21 & $0.126$ & 1, 2 & 17.72 & 17.41 & 0.600 & 0.610 \\
 & 4 & 1.39 & 23.78 & $-0.116$ & 39.35 & $-0.152$ & 3, 4 & 33.32 & 32.43 & 0.714 & 0.733 \\
 & 7 & 3.88 & 59.97 & $-0.249$ & 96.13 & $-0.293$ & 5, 6 & 58.86 & 56.94 & 1.019 & 1.053 \\
\midrule
\multicolumn{12}{@{}l}{\emph{Tanks and Temples}} \\
train & 2 & 0.26 & 4.58 & $1.334$ & 8.39 & $1.197$ & 1, 2 & 7.59 & 7.48 & 0.603 & 0.612 \\
 & 4 & 0.84 & 13.36 & $0.698$ & 23.51 & $0.512$ & 3, 4 & 16.57 & 16.21 & 0.807 & 0.825 \\
 & 7 & 3.49 & 46.15 & $0.369$ & 81.60 & $0.140$ & 4, 5 & 33.61 & 32.73 & 1.373 & 1.410 \\
truck & 2 & 0.24 & 4.25 & $1.951$ & 8.21 & $1.877$ & 1, 2 & 8.05 & 7.93 & 0.528 & 0.536 \\
 & 4 & 0.73 & 11.89 & $0.759$ & 21.45 & $0.655$ & 3, 4 & 19.15 & 18.80 & 0.621 & 0.632 \\
 & 7 & 2.78 & 38.36 & $0.363$ & 67.46 & $0.240$ & 5, 6 & 36.68 & 35.77 & 1.046 & 1.073 \\
\midrule
\multicolumn{12}{@{}l}{\emph{Deep Blending}} \\
drjohnson & 2 & 0.26 & 4.10 & $1.332$ & 9.18 & $1.288$ & 1, 2 & 8.99 & 8.87 & 0.456 & 0.462 \\
 & 4 & 0.87 & 12.76 & $0.563$ & 26.48 & $0.510$ & 3, 4 & 24.07 & 23.61 & 0.530 & 0.540 \\
 & 7 & 3.67 & 46.13 & $0.282$ & 92.35 & $0.216$ & 5, 6 & 58.16 & 56.67 & 0.793 & 0.814 \\
playroom & 2 & 0.26 & 4.41 & $0.898$ & 9.58 & $0.841$ & 1, 2 & 9.40 & 9.25 & 0.469 & 0.476 \\
 & 4 & 0.88 & 14.02 & $-0.021$ & 27.93 & $-0.082$ & 3, 4 & 25.88 & 25.26 & 0.542 & 0.555 \\
 & 7 & 3.73 & 50.98 & $-0.261$ & 97.63 & $-0.327$ & 5, 6 & 57.47 & 55.91 & 0.887 & 0.912 \\
\bottomrule
\end{tabular}
\par\smallskip
\parbox{0.92\textwidth}{\footnotesize The triangles and the \emph{same triangles} columns come from the first run of each scene. The curve of GoDe at our drop is the setting that is bold in Table~\ref{tab:gode-settings} and drawn in Figure~\ref{fig:gode-curves}; it is another run on \textit{garden}, \textit{room}, \textit{stump}, and \textit{treehill}. \emph{Levels}: the two levels between which the size is interpolated.}
\end{table*}

\end{document}